 \documentclass[final,5p,times,twocolumn]{elsarticle}

\usepackage[ruled,vlined]{algorithm2e}
\usepackage{amssymb}
\usepackage{amsmath}
\usepackage{graphicx}
\usepackage{booktabs}
\usepackage{dblfloatfix}
\usepackage{listings}
\usepackage{xcolor}
\usepackage{caption}
\usepackage{float}
\newfloat{listing}{htbp}{lol}
\usepackage{hyperref}
\usepackage[utf8]{inputenc}

\journal{.}

\begin{document}

\begin{frontmatter}

\title{SOM-Gold: Comparative Representation Learning Framework for Hyperspectral Mineral Exploration}

\author[t-ai]{Cheng Wang}
\author[iit, pingla]{Ayush Bansal}

\author[anu]{Ehsan Farahbakhsh}

\author[t-ai]{Rohitash Chandra}
\affiliation{organization={Transitional Artificial Intelligence Research Group, School of Mathematics and Statistics},
 addressline={UNSW Sydney}, 
 city={Sydney}, 
 country={Australia}}

\affiliation[t-ai]{organization={Centre for Artificial Intelligence and Innovation},
 addressline={Pingla Institute}, 
 city={Sydney}, 
 country={Australia}}

\affiliation[anu]{organization={Research School of Earth Sciences},
 addressline={ANU}, 
 city={Canberra}, 
 country={Australia}}
\begin{abstract}

Unsupervised machine learning methods have played a prominent role in
hyperspectral mineral exploration, where labelled geological data are scarce
and expensive to acquire. A conventional approach in this setting is to apply
dimensionality reduction followed by a separate clustering step. The
Self-Organising Map (SOM) provides an alternative by learning a
topology-preserving representation and grouping spectrally similar
observations within a single unsupervised framework. In this paper, we present
a comparative representation learning framework for hyperspectral mineral
exploration, comparing SOMs with selected dimensionality reduction methods
combined with $k$-means clustering. The dimensionality reduction methods
include principal component analysis (PCA), canonical autoencoders (CAE),
and stacked autoencoders (SAE). We utilise EnMAP hyperspectral imagery covering approximately
900~km$^2$ of the Tibooburra gold district in northwestern New South Wales,
Australia. Our objective is to discriminate metamorphic Kanimblan basement
from surrounding sedimentary cover, where known alluvial gold workings are
concentrated around basement margins. The results show that overall accuracy
favours the dimentionality reduction with  $k$-means approaches (0.879--0.897), largely reflecting the
dominance of the Cenozoic cover. In contrast, the SOM achieves the highest
balanced accuracy (0.563) and Kanimblan basement recall (0.766), compared
with the
dimensionality-reduction approaches. These findings demonstrate the importance of
exploration-oriented evaluation for unsupervised hyperspectral mapping and
highlight the potential of topology-preserving representation learning for
reconnaissance mineral exploration.
\end{abstract}


\end{frontmatter}

\section{Introduction}
\label{Intro}
Geological mapping is a fundamental tool for interpreting subsurface structures and geological history through the spatial distribution and relationships of surface rock units \cite{maltman2012geological}. It underpins applications across geoscience \cite{ostaficzuk2005current, mekonnen2008geological, richard1999geologic} and engineering \cite{dearman2013engineering, dearman1974engineering, griffiths2001engineering}, and is especially critical for mineral exploration \cite{brimhall2005role, marjoribanks2010geological}.
Although field-based mapping remains indispensable, remote sensing offers a cost-effective, large-scale, and rapid complement to it, particularly in regions where rugged terrain or restricted access limit ground surveys \cite{yu2012towards, nagar2024remote}. Satellite-based platforms provide multispectral and hyperspectral imagery at varying spectral resolutions, each offering different trade-offs for geological interpretation \cite{bishop2018geological}. Researchers have applied both supervised and unsupervised machine learning techniques to mineral exploration from such imagery, with demonstrated success in recognising complex geological patterns \cite{jooshaki2021systematic}.

Unsupervised methods offer a particular advantage for reconnaissance exploration: they do not require labelled training data, which is often scarce or expensive to obtain in geological surveys \cite{shirmard2022review}. Clustering and dimensionality reduction are among the most widely used unsupervised techniques in geological remote sensing, and researchers frequently combine the two to extract meaningful information from high-dimensional hyperspectral data \cite{shirmard2022review}. $k$-means clustering, which partitions pixels by spectral similarity, is a common choice for geological mapping \cite{nagar2024remote}: the algorithm iteratively assigns each pixel to its nearest cluster centroid and updates centroids from cluster membership, minimising within-cluster variance. Applying $k$-means to stacked autoencoder outputs, Nagar et al. \cite{nagar2024remote} achieved 90\% overall accuracy in mapping geological units in the Mutawintji region, Western NSW, Australia, discriminating effectively between geological units and vegetation cover using Landsat 8, ASTER, and Sentinel-2 data. Principal Component Analysis (PCA) \cite{jolliffe2016principal} transforms correlated spectral bands into uncorrelated principal components ordered by variance. In their review, Shirmard et al. \cite{shirmard2022review} discuss the use of selective PCA on specific ASTER spectral band subsets for mapping hydrothermal alteration zones in the Toroud-Chahshirin range, Central Iran. Nagar et al. \cite{nagar2024remote} separately reported that while PCA effectively reduces dimensionality, it yields lower clustering performance than nonlinear methods, suggesting that its linear transformation cannot fully capture the nonlinear spectral relationships present in geological materials. Despite this limitation, PCA remains widely used for its computational simplicity and interpretability.

Among unsupervised techniques, Self-Organising Maps (SOMs) \cite{sarparandeh2016application} are particularly promising for remote sensing analysis because they preserve topological relationships between input patterns. The technique has succeeded across diverse applications, including clustering hyperspectral data from Baffin Island, where it differentiated spectral features reliably and outperformed competing methods under substantial noise \cite{lovelock2025unsupervised}. In geoscience specifically, SOMs have clustered geochemical data to identify prospective gold deposits in northern Finland \cite{raatikainen2025self}. Building on this work, a more recent study applied SOMs to Martian mineral mapping \cite{lovelock2025unsupervised}, exploiting the model's capacity to handle high-dimensional inputs directly, without dimensionality reduction, while preserving topological structure. Relative to $k$-means clustering, the SOM allocated more resources to rare spectra, producing tighter, more distinct clusters and revealing the spatial and hierarchical organisation of mineral deposits. This topology preservation lets SOMs identify isolated mineral clusters that might otherwise go undetected, making them a compelling tool for unsupervised pattern recognition in planetary science, where labelled training data are scarce or absent.
These studies suggest that topology preservation may be particularly valuable for exploration problems in which rare or spatially isolated spectral signatures can be diagnostically important. Nevertheless, the effectiveness of SOMs for terrestrial hyperspectral geological mapping has not been sufficiently quantified against commonly used dimensionality-reduction and clustering pipelines.

This study addresses this gap by applying SOM analysis directly to full-dimensional EnMAP hyperspectral imagery from the Tibooburra region of New South Wales, Australia, and systematically comparing its performance with three established alternatives: $k$-means clustering following PCA, $k$-means following a conventional autoencoder, and $k$-means following a stacked autoencoder. The study area provides a challenging testbed because it contains geological units spanning multiple geological periods, including metamorphic basement rocks associated with the Kanimblan Tablelands Cycle (380--300 Ma), sedimentary sequences of the Great Australian Basin (65--418 Ma), and younger Cenozoic cover (0--65 Ma). This geological diversity produces substantial spectral heterogeneity and therefore provides an appropriate setting for evaluating unsupervised approaches to geological discrimination.

A further objective of this study is to examine how unsupervised geological mapping should be evaluated. Existing studies commonly assess clustering outputs through comparison with geological reference maps using aggregate measures such as overall accuracy. Such measures can be problematic in reconnaissance exploration because geological reference maps represent a particular level of geological generalisation, whereas hyperspectral observations may reveal genuine spectral heterogeneity within a mapped unit. Consequently, a method that identifies meaningful sub-class structure may receive a lower aggregate score despite providing information that is potentially valuable for exploration. We therefore complement conventional validation with balanced accuracy and per-unit recall, allowing the analysis to distinguish performance across geological units and reduce the influence of class imbalance. We further evaluate SOM performance using topology-preservation measures rather than relying exclusively on compactness-based clustering indices that are naturally aligned with centroid-based methods such as $k$-means.

The study makes five principal contributions. First, it evaluates SOMs using full-dimensional EnMAP hyperspectral data for reconnaissance mineral exploration, without applying an explicit dimensionality-reduction step, and provides a controlled comparison with three established reduction-and-clustering pipelines. Second, it demonstrates that aggregate validation against simplified geological reference maps can penalise methods that recover meaningful within-unit spectral heterogeneity, motivating the use of balanced accuracy and per-unit recall for exploration-oriented evaluation. Third, it evaluates SOMs using topology-preservation criteria and explicitly controls feature-space dimensionality and cluster number when comparing topology-preserving and non-topology-preserving approaches. Fourth, it assesses the statistical significance of pairwise performance differences and examines the stability of the methods across random initialisations. Finally, the complete processing workflow and reconstructed validation data derived from publicly available geological databases are released to facilitate independent reproduction and further benchmarking.

\section{Background and Related Work}

\subsection{Hyperspectral Remote Sensing for Geological Mapping}

Hyperspectral remote sensing provides substantially richer spectral information than conventional multispectral imagery due to   a larger number of   bands. Hyperspectral data has  enabled the detection of diagnostic absorption features associated with mineral composition and supports lithological, alteration, and mineralogical mapping. Peyghambari and Zhang~\cite{peygambhari2021hyperspectral} and Hajaj et al.~\cite{hajaj2024hyperspectral} demonstrated   that hyperspectral geological applications commonly involve atmospheric and radiometric correction, dimensionality reduction, endmember extraction, spectral classification, and mineral prospectivity analysis. El-Omairi and El Garouani~\cite{elomairi2023lithological} highlighted the increasing role of machine learning in lithological mapping, particularly where large remote-sensing datasets make manual interpretation impractical.

The emergence of satellite hyperspectral missions has increased the relevance of these methods for regional exploration. Asadzadeh and Chabrillat~\cite{asadzadeh2025enmap} demonstrated the utility of EnMAP for mineral exploration across multiple deposit types and exploration scales, including mapping alteration minerals and mineral compositions. Similarly, Sorrentino et al.~\cite{sorrentino2026hyperspectral} used EnMAP data to investigate structurally controlled Zn mineralisation in the Flinders Ranges of South Australia. These studies demonstrate the ability of EnMAP to provide mineralogical information relevant to exploration in diverse geological environments.

Despite these advantages, hyperspectral data present important computational and analytical challenges. The high number of correlated spectral bands increases dimensionality and can introduce redundancy. Illumination, atmospheric effects, weathering,  and within-unit spectral variability can complicate discrimination between geological materials. Dimensionality reduction and feature representation are central components of many hyperspectral processing pipelines. Recent reviews highlighted   that robust validation remains particularly important because geological reference data may be sparse, uncertain, or available only at a coarser scale than the hyperspectral observations \cite{hajaj2024hyperspectral,afifi2024tinto,elomairi2026satellite}.

\subsection{Unsupervised Learning for Mineral Exploration}

Machine learning methods have increasingly been incorporated into mineral exploration workflows to identify geological, geochemical, geophysical, and remote-sensing patterns that may be difficult to extract manually. Shirmard et al.~\cite{shirmard2022review} reviewed machine learning applications to remote sensing for mineral exploration and identified dimensionality reduction, clustering, classification, regression, and deep learning as major methodological categories. More recent reviews reported a shift towards deep learning and multisource representation learning while identifying limited labelled data, class imbalance, interpretability, and cross-region generalisation as continuing challenges \cite{hajaj2024hyperspectral,lee2026ai,yuan2026systematic}.

Unsupervised learning is particularly attractive at the reconnaissance stage because it does not require extensive labelled training data. $k$-means clustering is one of the most widely used approaches as it can provide clusters according to spectral similarity, which is useful for remote sensing data. However, its centroid-based objective emphasises within-cluster compactness and does not explicitly preserve neighbourhood relationships in the underlying feature space. Furthermore, for the case of multispectral and hyperspectral data, it is important to have a prior dimentionality reduction step before clustering, as done in earlier works \cite{nagar2024remote,shirmard2022review}. PCA is an attractive dimentionality reduction method as it provides an efficient linear transformation that concentrates variance into a smaller number of components; however, it can limit its ability to represent nonlinear relationships among spectral measurements. Farahbakhsh et al. \cite{farahbakhsh2026evaluation}  presented a systematic empirical evaluation of clustering algorithms for hyperspectral image segmentation by incorporating dimensionality reduction, hyperparameter optimisation and multiple intrinsic and extrinsic evaluation metrics. The results indicated that K-Means and Mini-Batch K-Means offered a strong balance of segmentation performance and computational efficiency.

The growing use of deep learning has expanded the range of nonlinear representations available for hyperspectral data. Pal~\cite{pal2024deep} reviewed CNNs, autoencoders, transformer models, and related architectures for hyperspectral classification, Song et al.~\cite{song2025deep} provided a review of deep-learning-based hyperspectral image classification and highlighted spectral, spatial, and spectral-spatial representations. Peyghambari and Zhang~\cite{peyghambhari2025deep} developed an unsupervised hybrid convolutional autoencoder that combined spectral-spatial representation learning with clustering for mineral mapping. These developments motivate comparison between conventional linear reduction, learned nonlinear latent representations, and alternative unsupervised representations such as SOMs.

\subsection{Autoencoders}

Among the dimensionality-reduction techniques that pair with unsupervised clustering, autoencoders have attracted particular interest for their ability to learn nonlinear representations directly from data \cite{berahmand2024autoencoders,bengio2013representation}. Autoencoders are unsupervised deep learning models consisting of an encoder that compresses input data into a lower-dimensional latent representation and a decoder that reconstructs the original data from this compressed representation. Autoencoders can learn nonlinear relationships in spectral data through their neural network architecture. Autoencoders have been used for processing remote sensing data \cite{liang2017remote,li2016stacked}. Unlike PCA, which performs only linear transformations, an autoencoder's latent representation can correspond to different minerals and geological units. In a remote sensing application, Nagar et al. \cite{nagar2024remote} implemented a stacked autoencoder comprising two constituent autoencoders, and the results showed that the stacked autoencoder significantly outperformed both PCA and the canonical autoencoder across all three satellite datasets.

\subsection{Self-Organising Maps}
\label{subsubsec:som_algo}


SOMs generate topologically structured feature maps by competitively learning spatial relationships in high-dimensional data: neurons arranged on a two-dimensional grid compete to represent each input, and the algorithm updates the winning neuron and its neighbours to match the input pattern more closely. This competitive learning process yields a map that preserves the topology of the original data while reducing its dimensionality, aiding visualisation and pattern recognition \cite{kohonen2002self}.  SOMs differ from conventional clustering techniques as they project high-dimensional data onto a typically two-dimensional topology-preserving grid. Rather than directly assigning observations to discrete clusters, SOMs organise similar observations into neighbouring map units, thereby facilitating both dimensionality reduction and visualisation of underlying data structure. Clusters may subsequently be identified from groups of neighbouring SOM units.  SOMs have been applied across diverse remote sensing tasks, including clustering hyperspectral data in noise-prone environments \cite{iranzad2013hyperspectral}. This includes identifying prospective gold deposits from geochemical data \cite{raatikainen2025self}, and mapping mineral distributions on the Martian surface \cite{lovelock2025unsupervised}.    SOM supports interpretation of complex mineral assemblages by preserving spatial relationships between spectral clusters, as shown in the processing of Martian surface data\cite{lovelock2025unsupervised}.

In summary, PCA, autoencoders, and SOMs represent three distinct approaches to extracting geological information from high-dimensional hyperspectral data. These include linear projection, learned nonlinear representation, and topology-preserving nonlinear mapping, respectively. Previous applications of these techniques to mineral exploration have largely evaluated them independently and using method-specific validation criteria, limiting direct comparison of their relative performance and interpretability. This gap motivates the unified comparative framework developed in the present study.


\subsubsection{SOM Algorithm}

The SOM algorithm is an iterative, competitive learning process that maps high-dimensional input data onto a low-dimensional grid structure while preserving topological relationships. The algorithm consists of three main phases: initialisation, competitive learning, and adaptation.
The SOM begins by creating a two-dimensional grid of neurons, typically arranged in a rectangular or hexagonal lattice. Each neuron $i$ in the grid carries a weight vector $w_i = [w_{i1}, w_{i2}, ..., w_{in}]$, where $n$ represents the dimensionality of the input data. We initialise these weight vectors with small random values between 0 and 1.

Initial parameters are set as follows:
\begin{itemize}
 
 \vspace{-0.2cm} \item Learning rate: $\alpha(0)$ -- typically between 0.1 and 1.0
 \vspace{-0.2cm} \item Neighborhood radius: $\sigma(0)$ -- usually set to cover a significant portion of the map
 \vspace{-0.2cm} \item Maximum number of iterations: $T_{max}$
\end{itemize}

\begin{algorithm}
\caption{Self-Organising Map Training}
\KwIn{Training dataset $X = \{x_1, x_2, \ldots, x_m\}$, grid size (rows $\times$ cols)}
\KwOut{Trained SOM with updated weight vectors}

\textbf{Initialize:}\\
\Indp
Create 2D grid of neurons\;
Initialize weight vectors $w_i$ randomly\;
Set $\alpha_0, \sigma_0, \tau_1, \tau_2, T_{\max}$\;
\Indm

\For{$t = 1$ \KwTo $T_{\max}$}{
 Select input vector $x(t)$ from training set\;

 \For{each neuron $i$}{
 Compute $D_i = \lVert x(t) - w_i(t) \rVert_2$\;
 }
 $WN \gets \arg \min_i D_i$\;

 \For{each neuron $i$}{
 Compute distance $r$ from $WN$ to neuron $i$\;
 Compute $h(r,t) = \exp\!\left(-\tfrac{r^2}{2\sigma(t)^2}\right)$\;
 Update $w_i(t+1) = w_i(t) + \alpha(t) \cdot h(r,t) \cdot (x(t) - w_i(t))$\;
 }

 $\alpha(t+1) = \alpha_0 \cdot \exp(-t/\tau_1)$\;
 $\sigma(t+1) = \sigma_0 \cdot \exp(-t/\tau_2)$\;
}
\Return trained SOM\;
\end{algorithm}

\begin{figure}[h]
 \centering
 \includegraphics[width=0.5\textwidth]{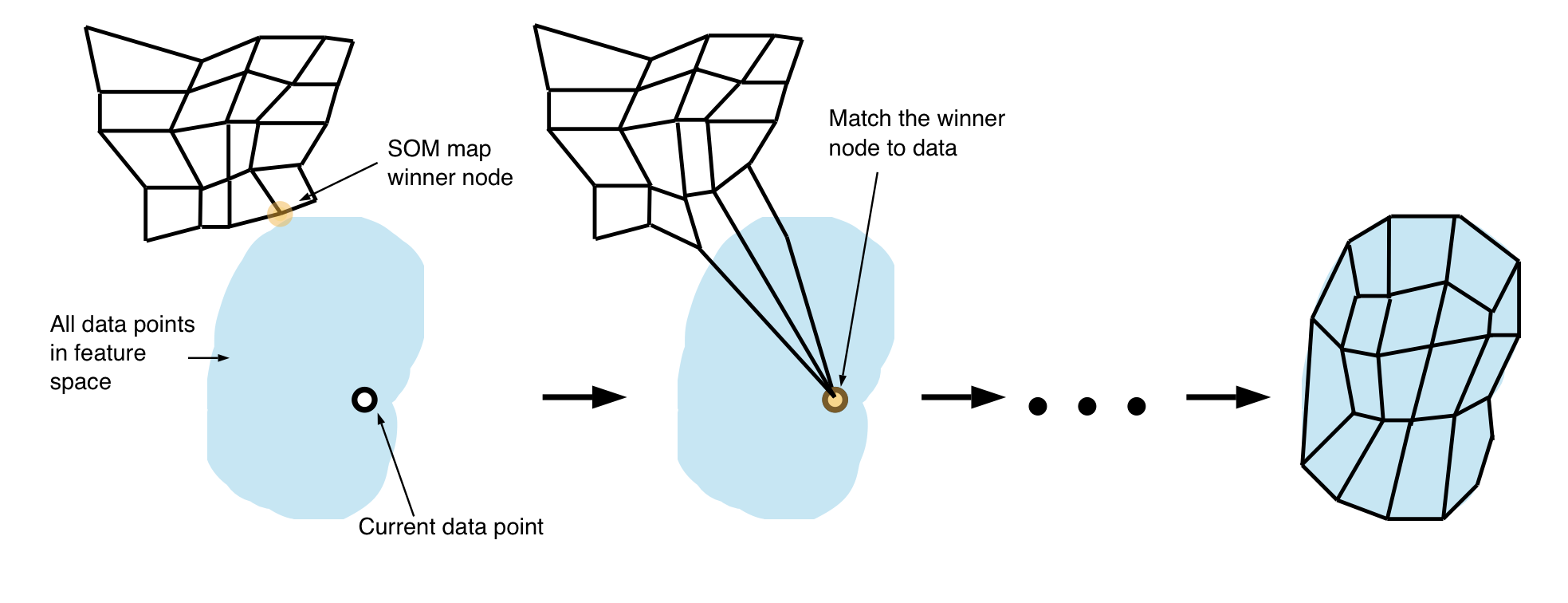}
 \caption{Illustration of training of SOM. The blue cloud represents the dataset in $n$ dimensions. The white dot denotes the currently selected data point. The yellow highlight marks the winner neuron on the initialised SOM map.}
 \label{fig:somtrain}
\end{figure}

This algorithm provides a powerful tool for dimensionality reduction while preserving the inherent structure of complex datasets, making it particularly valuable for hyperspectral image analysis and pattern recognition tasks. Figure~\ref{fig:somtrain} illustrates the SOM training process on the input dataset. The winner neuron and its neighbours update their weights (positions) towards the current input sample. After $n$ iterations, the entire SOM map wraps around the dataset while preserving the topological relationships between clusters. 



\begin{figure}[H]
 \centering
 \includegraphics[width=0.5\textwidth]{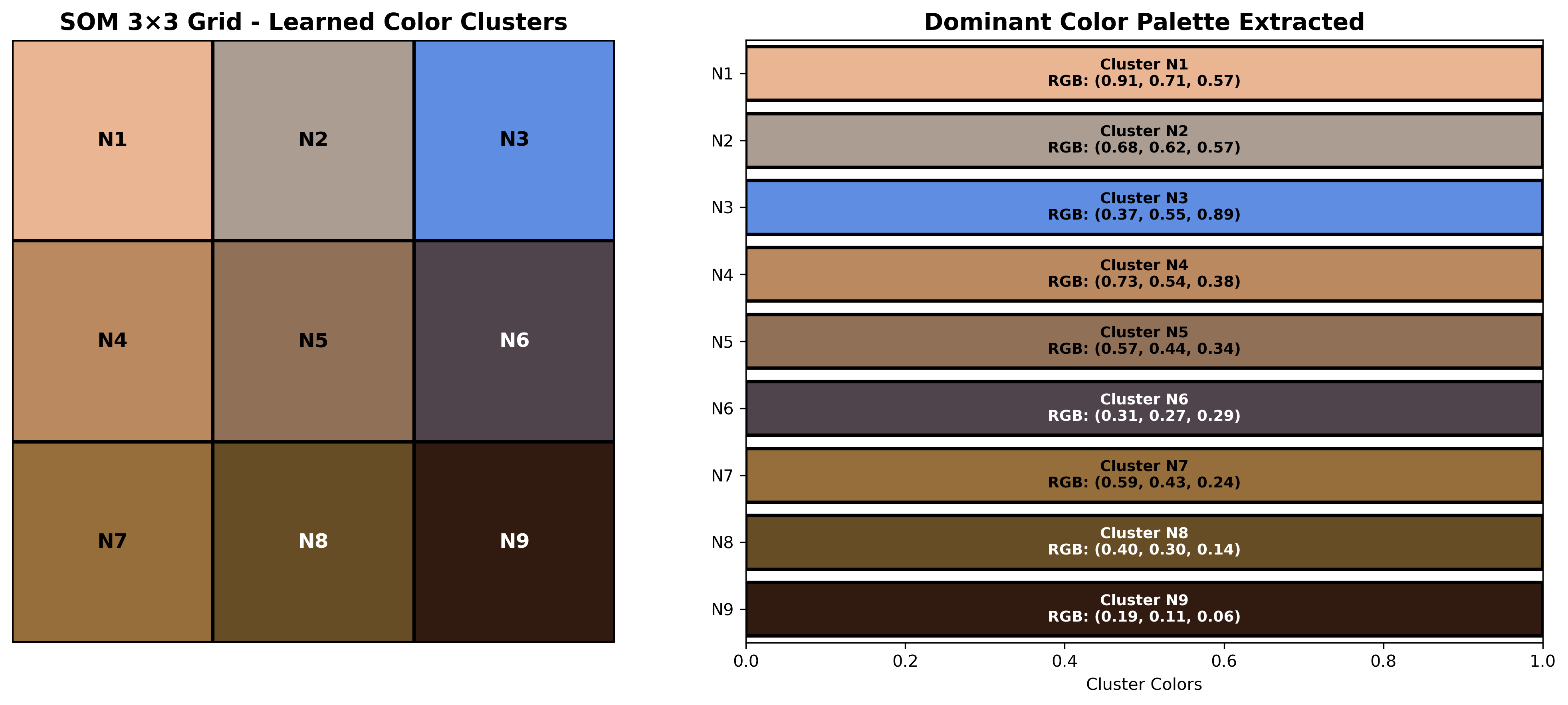}
 \caption{Example of grouping colours as shown in Figure \ref{fig:SimpleExampleResult}.}
 \label{fig:SimpleExampleColour}
\end{figure}

\begin{figure}[H]
 \centering
 \includegraphics[width=0.5\textwidth]{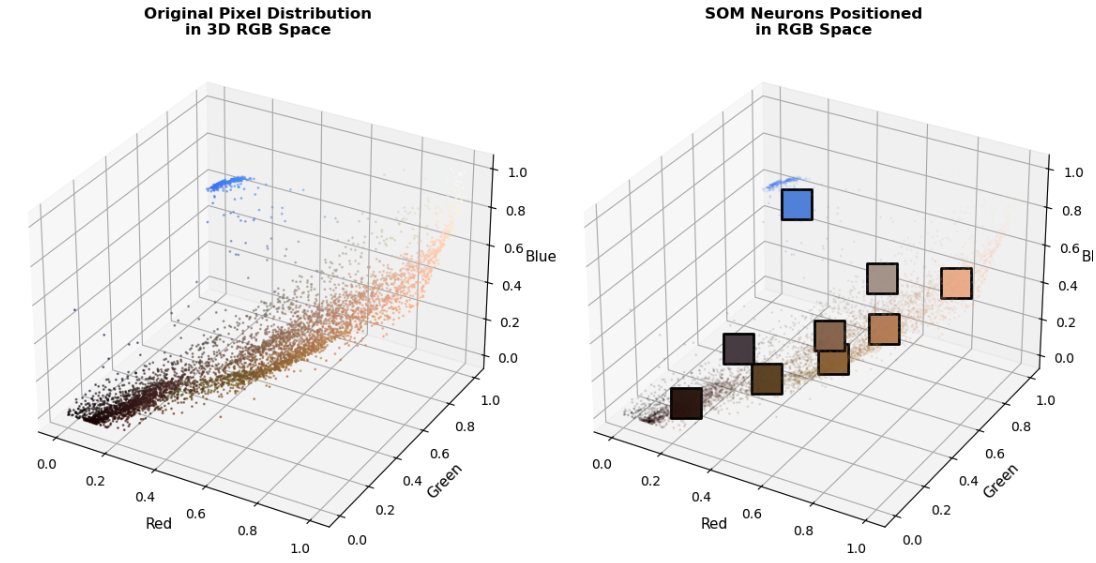}
 \caption{Example of grouping distribution in RGB feature space as given in Figure \ref{fig:SimpleExampleColour}.}
 \label{fig:SimpleExampleResult}
\end{figure}

Figures~\ref{fig:SimpleExampleColour}--\ref{fig:SimpleExampleResult} illustrate a simple example of the SOM output that our implemented code generates.

\begin{figure}[h]
 \centering
 \includegraphics[width=0.5\textwidth]{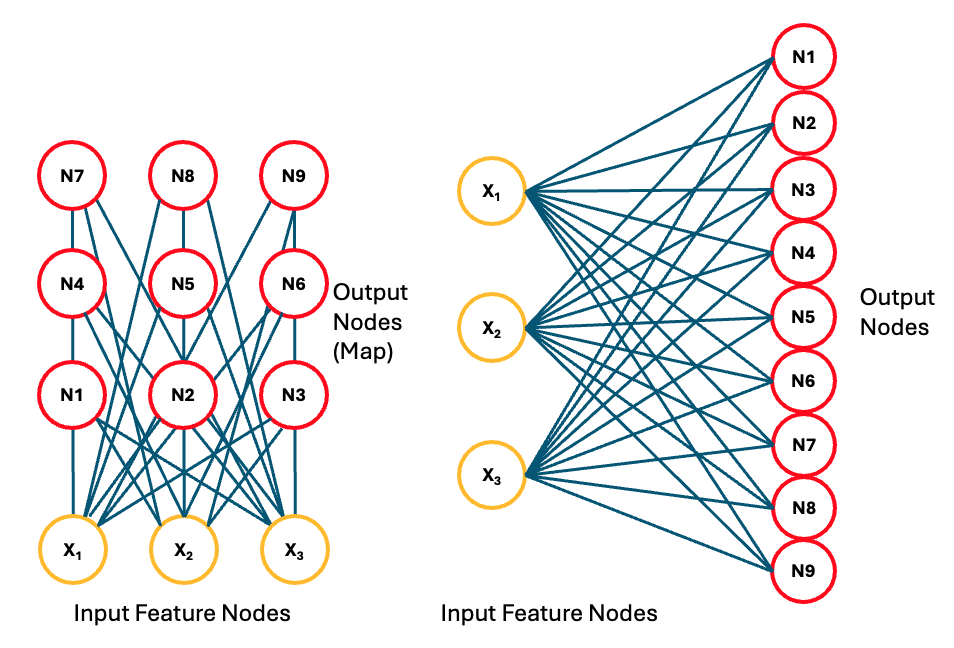}
 \caption{Simple SOM implementation using input feature nodes.  }
 \label{fig:SOMEx}
\end{figure}

We consider a simple network configuration in Figure~\ref{fig:SOMEx} To illustrate the Self\-Organising Map (SOM) algorithm,  where node N1 connects to input variables $x_1$, $x_2$, and $x_3$, each connection carrying an associated weight. $x_1$, $x_2$, and $x_3$ can represent the feature space, such as (R,G,B) in normal images. We define the SOM map with a size of $3 \times 3$, i.e 9 clusters in total. The initialisation step assigns random small numbers between 0 and 1 to each connection weight. This random initialisation ensures that the network begins training from an unbiased starting position.

For each input data row in the $ | X | $- dimensional input space, the algorithm computes the distance between the input data and each node ($N1$ to $N9$). We calculate the distance between row 1 data and node $N1$ using the Euclidean distance formula $D_{11} = \sqrt{ \sum_{i=1}^{3} \bigl(x_i(t) - w_{1 i})^2 }$. After computing distances to all nodes, the algorithm selects the node with the smallest distance to the input data as the winner. In this example, assume node $N3$ has the smallest distance to row 1 data after the calculation. The algorithm therefore assigns row 1 data to $N3$, and updates the weights of $N3$ to bring it closer to the input data in the $|X|$ dimensional input space.

The weight update process follows specific rules:
\begin{itemize}
 \item For winning node $N3$: $w_{3i\_new} = w_{3i\_old} + \alpha(t) \times (x_{1i}-w_{3i\_old})$
 \item For neighbouring nodes (e.g. $N2$ or $N6$ with $r=1$): $w_{2i\_new} = w_{2i\_old} + \alpha(t) \times (x_{1i}-w_{2i\_old}) \times h(r,t)$
 \item Where $t$ is the time step, $\alpha(t)$ is the learning rate, which decreases over time $t$, and $h(r,t)$ is the Gaussian neighbourhood function with radius $r$, which shrinks over time $t$.
\end{itemize}

We can visualise the learning process as the gradual organisation of the network topology, where similar input patterns map to nearby nodes in the output space. This topological preservation is a key characteristic of the SOM algorithm, allowing for meaningful clustering and dimensionality reduction of high-dimensional input data.

\section{Methodology}

\subsection{Study area}
\label{subsec:study_area}
 
\begin{figure}[h]
 \centering
 \includegraphics[width=0.5\textwidth]{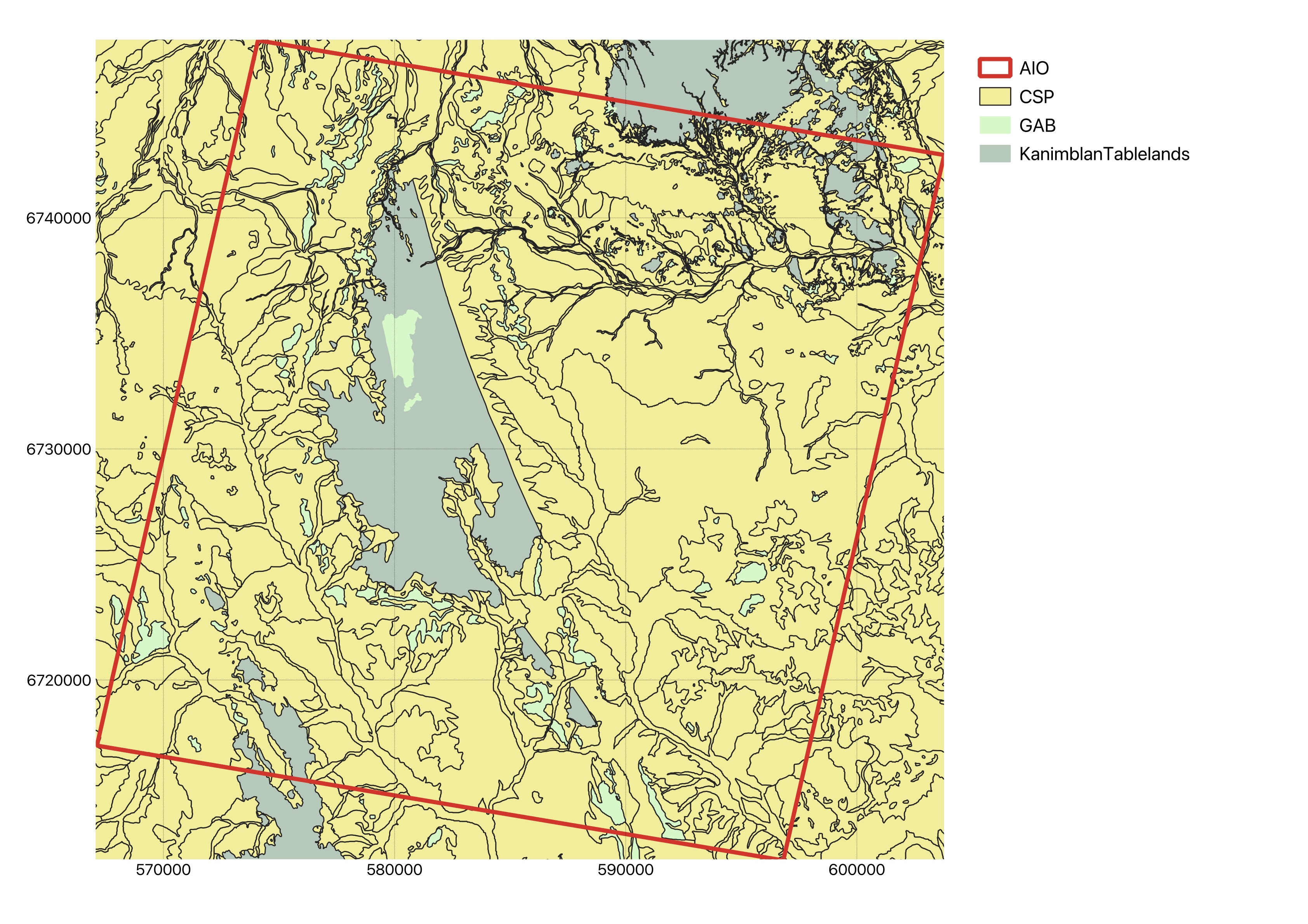}
 \caption{Simplified geological map of the area of interest obtained from MinView}
 \label{fig:geounits}
\end{figure}

We examine an area approximately 150 km north of our earlier work \cite{nagar2024remote} on geological mapping using multispectral imagery in the Broken Hill area. The study covers approximately 30 km $\times$ 30 km around Tibooburra in northwestern New South Wales (NSW), where several Cambrian to Devonian basement inliers—including Tibooburra, Warratta, Mt Poole, Mt Browne, and Gorge—occur within the Koonenberry Belt. The belt comprises predominantly Middle to Late Cambrian deep-water marine metasediments, including slates, phyllites, psammites, and metasandstones, together with local rhyolitic volcaniclastic units and intrusions ranging from dykes to Early Devonian granodioritic plutons (410--412 Ma). Figure~\ref{fig:geounits} shows that alluvial, residual, and colluvial deposits, together with sedimentary rocks, dominate the broader landscape.

\begin{figure}[h]
 \centering
 \includegraphics[width=0.5\textwidth]{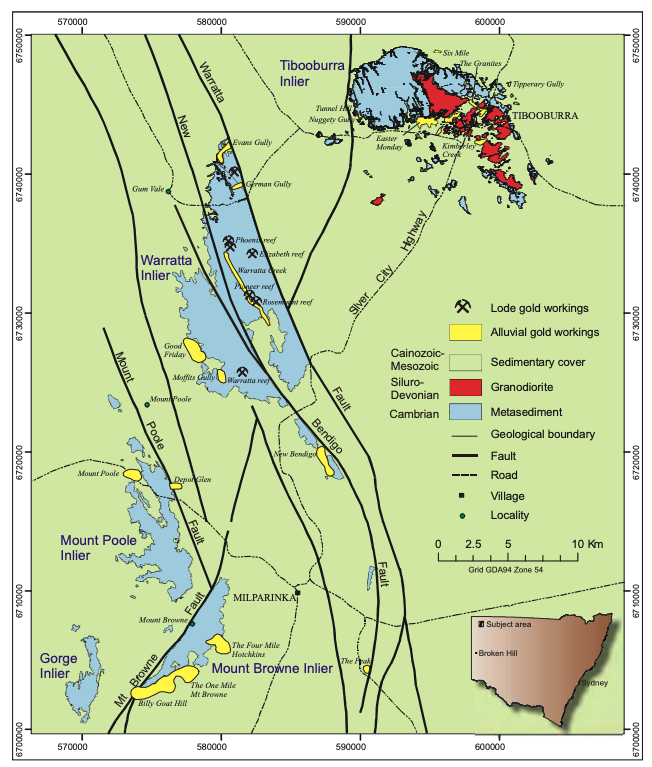}
 \caption{Geological map of the Tibooburra-Milparinka area showing basement inliers and gold occurrences obtained from \cite{fabris2006comparison}}
 \label{fig:goldmap}
\end{figure}

The region also contains significant gold mineralisation. Primary orogenic gold deposits occur mainly within quartz-vein networks of the Warratta Inlier, which produced approximately 217.5 kg of gold at an average grade of 20.5 g/tonne and formed around 440 Ma. Secondary alluvial deposits account for approximately 90\% of the district's total production of about 1870 kg and occur mainly within Cretaceous basal conglomerates surrounding the Tibooburra and Mt Browne inliers. These deposits make the Warratta Inlier the most prospective setting for hard-rock gold exploration, while the other inliers provide further opportunities for alluvial gold exploration \cite{fabris2006comparison, lemetibooburra}. Figure~\ref{fig:goldmap} illustrates the distribution of known gold occurrences.

The approximately 900 km$^2$ study region contains three major geological provinces relevant to the classification task: the Cenozoic sedimentary province (CSP, 0--65 Ma), Great Australian Basin rocks (GAB, 65--418 Ma), and metamorphic facies associated with the Kanimblan Tablelands Cycle (380--300 Ma). This combination of diverse lithologies, weathering products, and mineralisation provides a suitable testbed for evaluating unsupervised clustering methods for spectral mineral mapping.

We acquired hyperspectral imagery from the Environmental Mapping and Analysis Program (EnMAP) satellite \cite{guanter2015enmap}, which provides 224 contiguous spectral bands spanning the visible to shortwave infrared (VNIR-SWIR) range. The dataset, ENMAP01-L2A-DT0000160657, was acquired on October 16, 2025, and covers UTM Zone 54S (EPSG:32754), extending from 567,075 m to 603,765 m East and 6,712,245 m to 6,747,705 m North. The image contains 1,182 rows $\times$ 1,223 columns, corresponding to 1,445,586 pixels. We obtained simplified geological maps from the NSW Department of Regional NSW MinView database and used them as reference information for the major geological units within the image extent.

We preprocessed the EnMAP imagery extensively to address data-quality issues associated with spaceborne hyperspectral observations, including atmospheric absorption, sensor artefacts, and fill values representing areas without valid observations.

\subsubsection{Initial Data Loading and Normalization}

We loaded the EnMAP L2A surface reflectance product using the rioxarray library, which preserves geospatial metadata during processing. We replaced fill values (coded as -32768 in the raw data) with NaN to distinguish between valid low-reflectance values and areas of no data. We normalised the dataset from digital numbers to surface reflectance values by dividing by 10,000, yielding reflectance values in the range [0, 1].

\subsubsection{Band-wise Quality Assessment}

Initial analysis revealed that conventional pixel-wise filtering (removing any pixel containing NaN values) would eliminate the entire dataset, as atmospheric absorption bands resulted in at least 5 NaN values per pixel. To address this challenge, we implemented a band-wise validation approach:

\begin{enumerate}
 \item \textbf{Invalid Band Identification}: We evaluated each spectral band independently by calculating the band-wise mean across all pixels, and flagged bands returning NaN for the mean (indicating complete absence of valid data) for removal.
 
 \item \textbf{Band Removal}: We identified five bands (indices 130-134) corresponding to strong atmospheric water vapour absorption features as completely invalid and removed them from the dataset, reducing dimensionality from 224 to 219 bands while preserving all spectrally informative channels.
 
 \item \textbf{Scattered NaN Assessment}: We examined the remaining 219 bands
 for residual missing values. Once we excluded the five invalid bands and the
 pixels lacking coverage across all bands, no scattered NaN
 values remained within the retained subset, so no imputation was
 necessary. The 87,924,777 missing values present in the raw array
 correspond exclusively to the 401,483 pixels falling outside the sensor
 footprint ($401{,}483 \times 219$), which we removed in the following
 step.

 \item \textbf{Invalid Pixel Removal}: We removed pixels that were completely invalid across all 224 original bands (401,483 pixels, representing areas of no coverage) from the analysis, resulting in a final dataset of 1,044,103 valid pixels x 219 spectral bands.
\end{enumerate}

This preprocessing strategy proved critical for retaining maximum spatial coverage and spectral information. Unlike approaches that apply aggressive dimensionality reduction at the preprocessing stage, this method preserved the full 219-dimensional spectral information for input to the unsupervised learning algorithms.

\subsection{Comparative Representation Learning Framework}
\label{sec:framework}
\begin{figure*}
\centering
 \includegraphics[width=15cm]{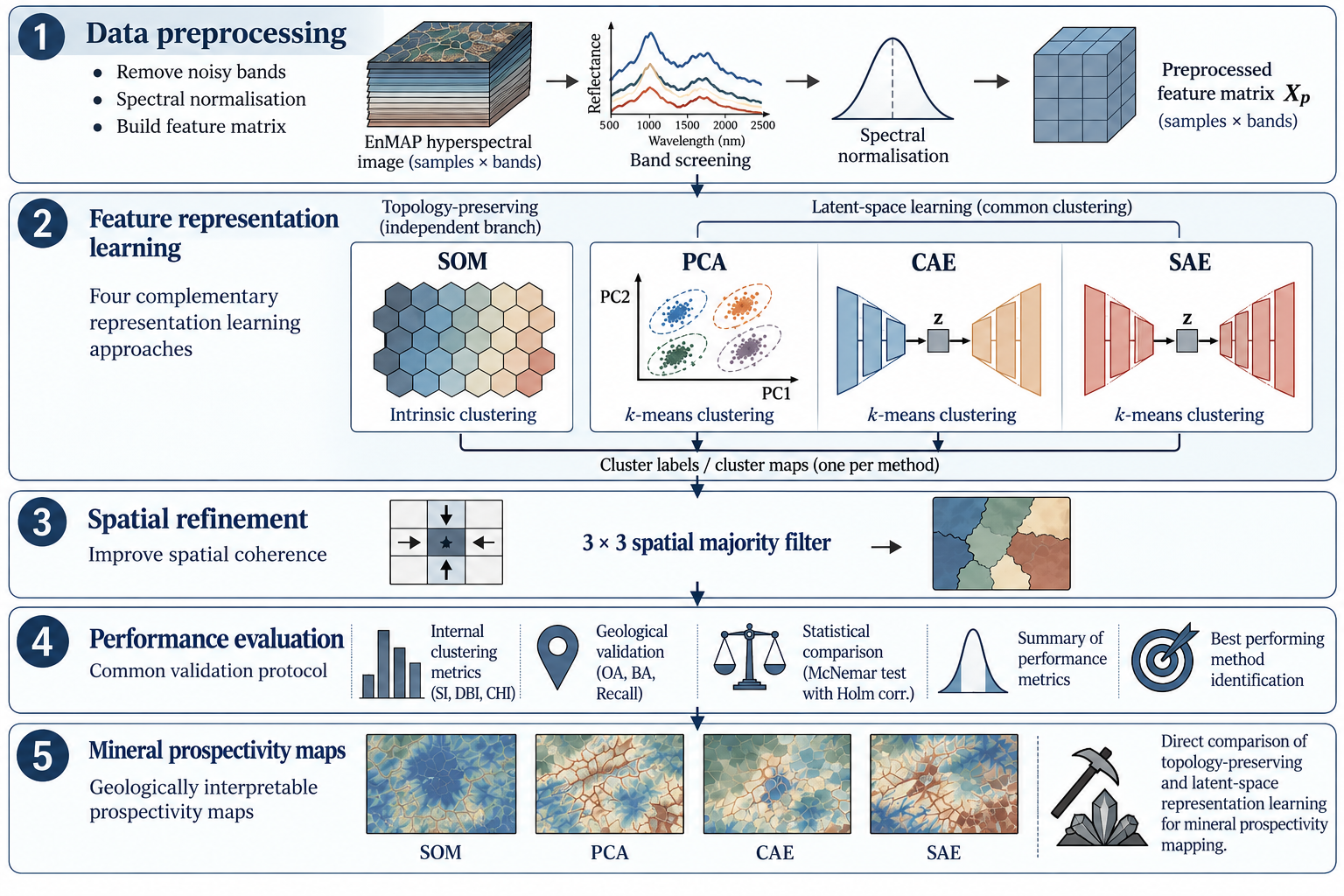}




 \caption{
Overview of  our unified comparative representation learning
framework for unsupervised mineral prospectivity mapping from EnMAP
hyperspectral imagery. The workflow consists of five modules: (1) data
preprocessing, (2) feature representation learning, (3) spatial refinement,
(4) performance evaluation and (5) mineral prospectivity mapping.  
}
\label{fig:fw}
\end{figure*}

We next present our unified comparative representation learning framework  for unsupervised mineral prospectivity
mapping from EnMAP hyperspectral imagery.
Figure~\ref{fig:fw} presents our    framework  that provides a common
experimental protocol for evaluating topology-preserving, linear and
nonlinear representation learning approaches under identical preprocessing,
spatial refinement and evaluation procedures.  

Our framework consists of five sequential modules, where the first module performs
data preprocessing to produce a standardised hyperspectral feature matrix. In this module, we process radiometrically corrected EnMAP imagery through
spectral quality control, remove noisy bands and implement feature normalisation to
ensure that each representation learning method receives identical input
data.  

In the  second module, we implement the core component of our framework that performs feature representation learning. We evaluate four methods that represent different representation learning paradigms. The
 SOM, which is relatively new to remote sensing data,  forms an independent topology-preserving branch,
where it performs representation learning and competitive clustering
simultaneously while preserving neighbourhood relationships within the
spectral manifold. In contrast,  PCA,
 CAE and SAE form three
independent feature-learning branches where PCA learns compact linear feature
representations through orthogonal projection, whereas CAE and SAE learn
nonlinear latent representations using encoder--decoder neural networks.
Since these approaches only produce feature representations, we apply an
identical $k$-means clustering algorithm with the same number of clusters
to each latent feature space. This design isolates the effect of feature
representation learning while ensuring that differences do not arise from
using different clustering algorithms.

The third module performs spatial refinement of the generated cluster maps.
Although we conduct clustering in spectral feature space, neighbouring
pixels frequently belong to the same geological unit. We therefore apply an
identical $3\times3$ spatial majority filter to all cluster maps
to suppress isolated misclassified pixels, reduce salt-and-pepper artefacts
and improve spatial coherence while preserving larger geological structures.
Applying the same refinement procedure across all methods further ensures
experimental consistency.

The fourth module evaluates the refined prospectivity maps using a common
validation protocol. We first compute internal clustering quality measures,
then perform geological validation against the reference
lithological map. We subsequently use balanced accuracy, class-wise recall
and exact McNemar significance tests with Holm correction to assess
classification performance and determine whether differences between
representation learning methods are statistically significant. Employing an
identical evaluation strategy enables an unbiased comparison between
topology-preserving, linear and nonlinear representation learning
approaches.

Finally, the fifth module generates mineral prospectivity maps for each
representation learning method. Since every approach shares the same
preprocessing, spatial refinement and evaluation pipeline, the resulting
differences in mapping performance primarily reflect the capability of the
underlying representation learning strategy to capture meaningful geological
structure within the hyperspectral imagery. Our framework therefore
provides a unified and reproducible methodology for systematically comparing
representation learning techniques for unsupervised hyperspectral mineral
prospectivity mapping.

\subsection{Implementation}
\label{subsec:methods} 


The  SOM  learns a topology-preserving representation of
the 219-dimensional hyperspectral feature space without explicitly reducing
its dimensionality. Unlike the remaining approaches, SOM simultaneously
learns feature representations and performs clustering through competitive
learning, producing prototype vectors that preserve neighbourhood
relationships within the spectral manifold.
We used a rectangular $3\times3$ lattice consisting of nine neurons, where
each neuron contained a 219-dimensional weight vector.  We trained the SOM for one epoch using all 1,044,103 valid
pixels with shuffled sample ordering, ensuring that every
pixel contributed equally to prototype learning. We adopted a Gaussian
neighbourhood function with an initial learning rate of
$\alpha_0=0.1$ and neighbourhood radius $\sigma_0=0.5$.  After training, we assigned each pixel to its best matching unit (BMU) to
generate the SOM cluster map. We computed the cluster label as

\begin{equation}
\mathrm{Cluster}_i=r\,n_{\mathrm{cols}}+c,
\end{equation}

where $(r,c)$ denotes the lattice coordinates of the winning neuron.


In the case of PCA, we retained the first ten principal components, which explained 99.64\% of
the total spectral variance. Preliminary experiments showed that
standardising reflectance values before PCA slightly reduced clustering
performance. Consequently, we applied PCA directly to the reflectance data. We then clustered the resulting 10-dimensional feature vectors using the
common $k$-means procedure described in the unified framework. We selected
the number of clusters using the elbow criterion ($k=4$).  Appendix\ref{app:implementation} summarises the remaining clustering parameters.


In CAE, the  encoder compresses the
219-dimensional spectral vectors through hidden layers containing six and
four neurons into a two-dimensional latent representation, while the decoder
reconstructs the original spectra using a symmetric architecture
(Table~\ref{tab:ca_architecture}).
We used SELU activation functions in the hidden layers because of their
self-normalising properties, whereas the sigmoid output layer constrained the
reconstructed reflectance values to the interval $[0,1]$. We optimised the
network using an $L_1$-regularised mean squared reconstruction loss and the
Adam optimiser. After training, we clustered the two-dimensional latent
representation using the common $k$-means procedure with $k=4$. Appendix
\ref{app:implementation} summarises the complete training hyperparameters.


In SAE, each stage refines the representation that the previous stage
produced, allowing the network to extract progressively more abstract spectral
features. Table~\ref{tab:sa_architecture} summarises the complete network
architecture. We trained each autoencoder independently using the same optimisation
strategy we adopted for the CAE. The third autoencoder produced the final
two-dimensional latent representation, which we subsequently clustered using
the common $k$-means procedure with $k=4$. 

 \subsection{Cluster Quality Assessment}
 \label{subsec:metrics}


We evaluated clustering performance using both internal validation metrics (which assess cluster quality without external labels) and external validation metrics (which compare clustering results against geological ground truth from the MinView simplified geological map).

\subsubsection{Internal Validation Metrics}
\paragraph{Davies-Bouldin Index}
The Davies-Bouldin (DB) \cite{davies1979cluster} index measures the average similarity between each cluster and its most similar cluster, considering both cluster scatter and separation:
\begin{equation}
\text{DB} = \frac{1}{k} \sum_{i=1}^{k} \max_{j \neq i} \left( \frac{\sigma_i + \sigma_j}{d(c_i, c_j)} \right)
\end{equation}
where $\sigma_i$ is the average distance of points in cluster $i$ to their centroid, $c_i$ is the centroid of cluster $i$, and $d(c_i, c_j)$ is the distance between centroids. Lower DB values indicate better clustering, with well-separated clusters having distinct centroids and tight internal cohesion.

The silhouette coefficient measures how similar each sample is to its own cluster compared to other clusters:
\begin{equation}
s(i) = \frac{b(i) - a(i)}{\max(a(i), b(i))}
\end{equation}
where $a(i)$ is the mean intra-cluster distance and $b(i)$ is the mean nearest-cluster distance. Values range from -1 to 1, with higher values indicating better-defined clusters.
The two preceding indices measure within-cluster compactness relative to
between-cluster separation. This is precisely the objective that $k$-means
minimises by construction, so evaluating a SOM against a $k$-means variant
using these indices alone favours the latter for reasons unrelated to
geological utility. We therefore additionally report the two quality measures
specific to self-organising maps.

The quantisation error is the mean distance between each input vector and its
best-matching unit. It measures how faithfully the learned prototypes
represent the data:
\begin{equation}
\text{QE} = \frac{1}{N}\sum_{i=1}^{N} \lVert x_i - w_{b(i)} \rVert_2
\end{equation}
where $b(i)$ denotes the index of the best-matching unit for input $x_i$ and
$w_{b(i)}$ is its weight vector.

The topographic error is the proportion of inputs whose first and second
best-matching units are not adjacent on the lattice, and quantifies topology
preservation directly \cite{kiviluoto1996topology}:
\begin{equation}
\text{TE} = \frac{1}{N}\sum_{i=1}^{N} u(x_i), \quad
u(x_i) = \begin{cases}
1 & \text{if BMU}_1, \text{BMU}_2 \text{ non-adjacent} \\
0 & \text{otherwise}
\end{cases}
\end{equation}
Lower values are preferable for both measures. We generally regard $TE<0.05$ as indicating good topology preservation. 



We implemented all experiments in Python and performed the computations on a standard CPU-based workstation without GPU acceleration. We used float32 precision and batch processing to analyse the entire one-million-pixel dataset without spatial subsampling. We seeded all random number generators to ensure reproducibility.

\section{Results}
\label{sec:results}
We present the outcomes of the four methods (SOM, PCA, CAE, and SAE) applied to the EnMAP hyperspectral data from the Tibooburra region. We first report hyperparameter selection for the SOM  and  dimensionality-reduction methods. Table~\ref{tab:main_results}  presents whether the validation metric weights geological units by their areal extent or by their exploration relevance.

\subsection{$K$-means with PCA}
\label{subsec:pca_results}

\begin{figure}[htbp!]
 \centering
 \includegraphics[width=0.5\textwidth]{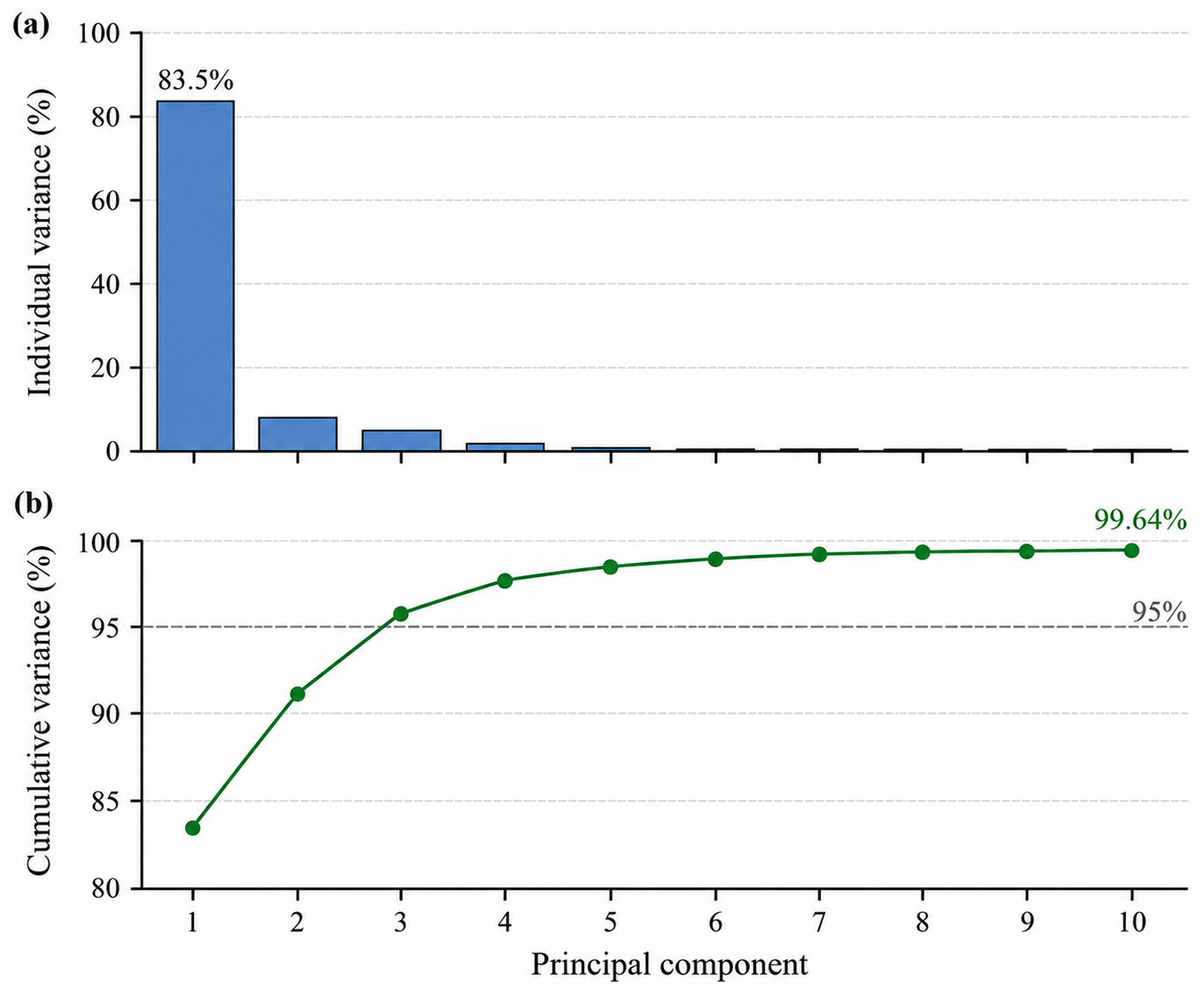}
 \caption{Explained variance ratio (bars) and cumulative
explained variance (line) for the first 10 principal components. These 10
components jointly capture 99.64\% of total spectral variance.}
 \label{fig:pca_variance}
\end{figure}

We used PCA to reduce the 219-dimensional spectral data to 10 principal components, capturing 99.64\% of the cumulative variance. This 22-fold reduction in dimensionality, achieved while retaining nearly all spectral information, reflects the strong band-to-band correlation typical of hyperspectral reflectance data: neighbouring wavelengths respond to overlapping absorption features, so most of the 219 original bands are largely redundant. Figure~\ref{fig:pca_variance} shows the explained variance ratio for each of the first 10 principal components and the cumulative explained variance.

\begin{figure}[h]
 \centering
 \includegraphics[width=0.5\textwidth]{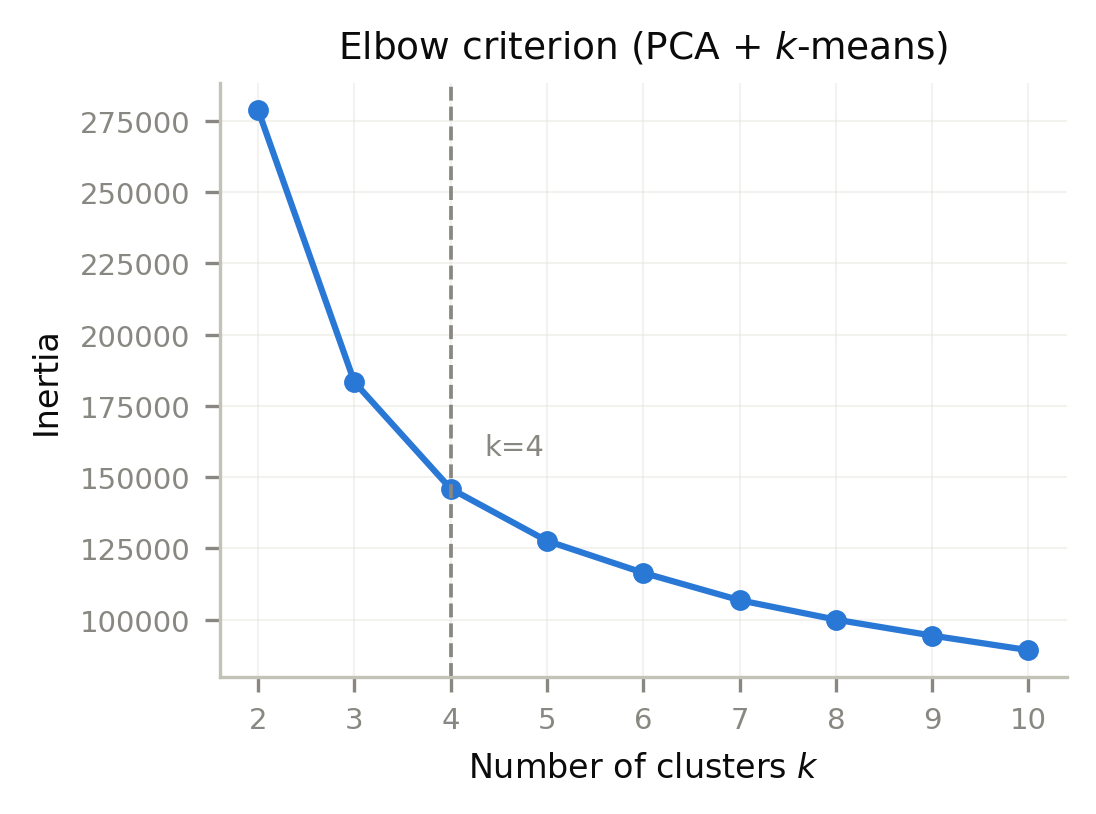}
 \caption{Within-cluster sum of squares (inertia)  on the 10-dimensional PCA representation, with the elbow at
$k=4$.}
 \label{fig:pca_elbow}
\end{figure}

We next utilise $k$-means clustering and hence investigate what suitable value for $k$ can be used. Figure~\ref{fig:pca_elbow} displays the within-cluster sum of squares (inertia), with the elbow occurring at $k=4$  , adopted for the PCA. 

We apply the elbow method to the canonical autoencoder latent representation and identify $k=4$ as the optimal number of clusters, consistent with the PCA.  We find that $k=4$ is the optimal number for the stacked autoencoder, consistent with the canonical autoencoder result. Figure~\ref{fig:model_comparison_maps} presents a side-by-side comparison of the filtered classification maps from all four methods, enabling visual assessment of spatial patterns and cluster coherence.

\subsection{Self-Organising Map}
\label{subsec:som_results}



Table~\ref{tab:grid_selection} reports the SOM results, where we find that the quantisation error decreases monotonically as the lattice grows.
The topographic error behaves differently as it remains negligible up to nine neurons,
rises by an order of magnitude at $4\times4$, and reaches 0.115 at $5\times 5$,
indicating that larger lattices increasingly fail to preserve the neighbourhood
structure that motivates using a SOM. The $3\times3$ lattice therefore occupies
the point at which representation accuracy improves substantially over smaller
maps whilst topology preservation remains essentially intact, so we adopt it
for all subsequent analysis. Figure~\ref{fig:som_grid_size_comparison_maps}
shows the corresponding classification maps.

\begin{table}[htbp]
\centering
\caption{SOM lattice size selection. Quantisation error (QE) falls with
lattice size, whilst topographic error (TE) degrades beyond $3\times3$. Lower
is better for both measures.}
\label{tab:grid_selection}
\begin{tabular}{lccc}
\hline
\textbf{Lattice} & \textbf{Clusters} & \textbf{QE} & \textbf{TE} \\
\hline
$2\times2$ & 4 & 0.358 & 0.000 \\
$2\times3$ & 6 & 0.322 & 0.000 \\
$3\times3$ & 9 & 0.301 & 0.004 \\
$4\times4$ & 16 & 0.250 & 0.023 \\
$5\times5$ & 25 & 0.226 & 0.115 \\
\hline
\end{tabular}
\end{table}

\subsubsection{Sensitivity to Neighbourhood Radius}
\label{subsubsec:sigma_sensitivity}

The neighbourhood radius $\sigma$ governs how strongly the update of a winning
neuron propagates to its lattice neighbours, and is therefore the parameter
most directly controlling the trade-off between topological ordering and
spectral specificity. We evaluated $\sigma \in \{0.5, 1.0, 1.5, 2.0\}$ at one
and three training epochs, holding $\alpha_0 = 0.1$ and the $3\times3$ lattice
fixed (Table~\ref{tab:sigma_sensitivity}).

The results reveal a trade-off that compactness-based indices do not expose.
Larger neighbourhood radii yield excellent topographic error, reaching 0.0008
at $\sigma = 2.0$, but recover none of the basement unit. Strong neighbourhood
coupling causes all nine prototypes to converge towards the spectral signature
of the Cenozoic cover, which occupies 86\% of the scene; the resulting map is
topologically well-ordered but geologically uninformative. Only $\sigma = 0.5$
retains sufficient prototype independence to isolate the volumetrically minor
basement signature, recovering 0.766 of it whilst still achieving a topographic
error of 0.0038.

We find tha the training duration exhibits a similar tension. Extending training from one to
three epochs reduces quantisation error, as prototypes fit the data more
closely, but degrades topographic error from 0.0038 to 0.218 and reduces
basement recall from 0.766 to 0.720. This occurs because the neighbourhood
radius decays across epochs, so additional epochs progressively decouple
neighbouring neurons. We therefore adopt $\sigma = 0.5$ with single-epoch
training. This is optimal both for topology preservation and for the
exploration objective.

\begin{table}[htbp]
\centering
\caption{Sensitivity to neighbourhood radius and training duration
($3\times3$ lattice, $\alpha_0 = 0.1$), showing   quantisation error (QE) and  
topographic error (TE). Large $\sigma$ yields excellent topology preservation but
no basement discrimination.}
\label{tab:sigma_sensitivity}
\begin{tabular}{cccccc}
\hline
$\sigma$ & \textbf{Epochs} & \textbf{QE} & \textbf{TE} &
\textbf{Basement recall} & \textbf{$\kappa$} \\
\hline
\textbf{0.5} & \textbf{1} & 0.301 & 0.004 & \textbf{0.766} & 0.507 \\
0.5 & 3 & 0.277 & 0.218 & 0.720 & 0.527 \\
1.0 & 1 & 0.354 & 0.003 & 0.000 & 0.000 \\
1.0 & 3 & 0.285 & 0.087 & 0.659 & 0.516 \\
1.5 & 1 & 0.420 & 0.006 & 0.000 & 0.000 \\
1.5 & 3 & 0.315 & 0.003 & 0.000 & 0.000 \\
2.0 & 1 & 0.482 & 0.003 & 0.000 & 0.000 \\
2.0 & 3 & 0.342 & 0.001 & 0.000 & 0.000 \\
\hline
\end{tabular}
\end{table}

\subsubsection{Quantitative Comparison}
\label{subsubsec:quantitative}

Table~\ref{tab:main_results} reports all validation metrics for the four
methods. The results divide sharply according to whether a metric weights
geological units by their areal extent. In terms of overall accuracy, which counts every pixel equally, the three
$k$-means variants rank above the SOM, with $k$-means and PCA highest at 0.897
against the SOM's 0.873. The Cenozoic cover, which occupies 86\% of the scene,
dominates this metric, and a classifier assigning every pixel to
that unit would attain 0.86 without providing any exploration value.

The balanced accuracy weights each geological unit equally. SOM attains the highest value at 0.563, the stacked
autoencoder follows at 0.559, and PCA ranks lowest at 0.525. The same ordering holds
for recall of the metamorphic basement unit, where the SOM recovers 0.766 of
basement pixels against 0.606 for PCA, a margin of 16 percentage points.
Cohen's $\kappa$, which corrects for chance agreement, is comparable across all
four methods, ranging narrowly from 0.507 to 0.521.
The permutation-invariant metrics ARI and NMI are uniformly low, between 0.022
and 0.092. This is expected rather than anomalous as both penalise the
subdivision of a reference class into multiple clusters.  SOM's nine
clusters necessarily partition each of the three reference units and
records the lowest ARI at 0.022 precisely because it resolves the most
sub-class structure.


\begin{table*}[htbp]
\centering
\caption{Validation metrics for the four unsupervised methods, computed
against the three-class geological reference.  We
calculate overall accuracy,
balanced accuracy, $\kappa$ and basement recall after majority-vote
assignment of clusters to reference classes; ARI (Adjusted Rand Index) and
NMI (Normalised Mutual Information) are
permutation-invariant and require no assignment. Bold marks the best value in
each column. We report intrinsic indices in each method's own clustering space; they are not directly comparable across methods.}
\label{tab:main_results}
\begin{tabular}{lccccccc}
\hline
\textbf{Method} & \textbf{OA} & \textbf{Balanced} & \textbf{$\kappa$} &
\textbf{Basement} & \textbf{ARI} & \textbf{NMI} & \textbf{Clusters} \\
 & & \textbf{accuracy} & & \textbf{recall} & & & \\
\hline
SOM & 0.873 & \textbf{0.563} & 0.507 & \textbf{0.766} & 0.022 & 0.107 & 9 \\
$k$-means + PCA & \textbf{0.897} & 0.525 & 0.514 & 0.606 & \textbf{0.092} & \textbf{0.155} & 4 \\
$k$-means + CA & 0.893 & 0.538 & \textbf{0.521} & 0.653 & 0.089 & 0.150 & 4 \\
$k$-means + SA & 0.879 & 0.559 & 0.516 & 0.747 & \textbf{0.092} & 0.149 & 4 \\
\hline
\end{tabular}
\end{table*}

\subsubsection{Confusion Matrix Analysis}

We generated normalised confusion matrices to visualise the spatial correspondence between predicted clusters and true geological units (Kanimblan, GAB, CSP) from the MinView map. Each matrix element represents the proportion of pixels from a given geological unit assigned to each cluster, revealing spatial patterns of agreement and misclassification. Figure~\ref{fig:confusion_matrices} shows these matrices for all four methods; the Kanimblan row reproduces the basement recall values in Table~\ref{tab:main_results} (0.606--0.766) while additionally showing how each method distributes the remaining, unrecovered basement pixels between the two sedimentary cover classes, a pattern we return to when interpreting Kanimblan-focused performance in Section~\ref{sec:discussion}.

We calculated all metrics using scikit-learn's implementation on the respective feature spaces (219-dimensional for SOM, 10-dimensional for PCA, 2-dimensional for both autoencoders).

\subsection{Visualization and Geological Validation}
\label{subsec:visualization}

\begin{figure*}[htbp!]
 \centering
 \includegraphics[width=\textwidth]{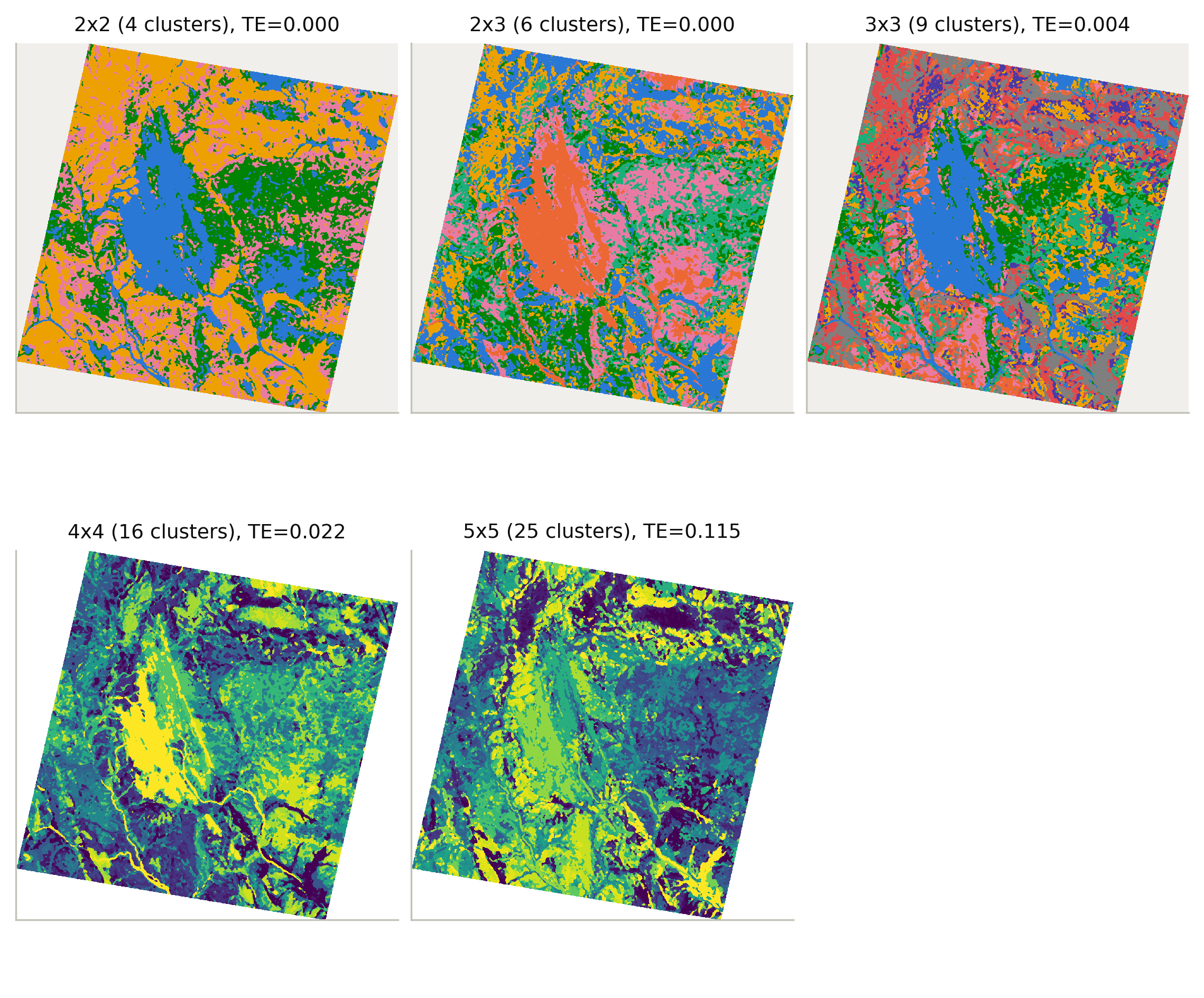}
 \caption{SOM classification maps for each candidate lattice size (2$\times$2
through 5$\times$5) evaluated in Table~\ref{tab:grid_selection}. Larger
lattices resolve finer spectral detail but increasingly fragment spatially
coherent geological units as topographic error rises, the $3\times3$
configuration balances these competing effects.}
 \label{fig:som_grid_size_comparison_maps}
\end{figure*}

\begin{figure*}[htbp!]
 \centering
 \includegraphics[width=\textwidth]{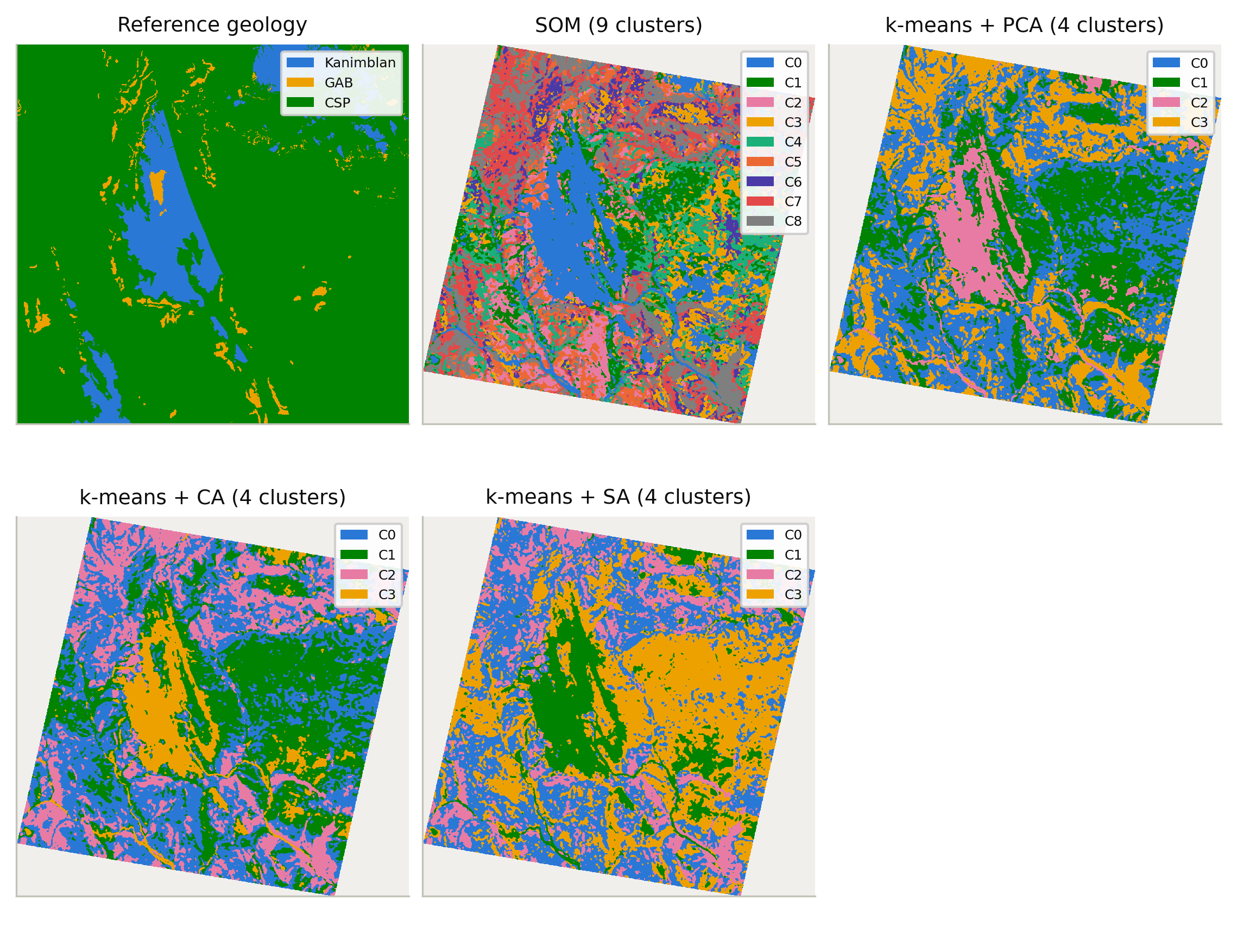}
 \caption{Spatial comparison of the four post-processed classification maps
(SOM, $k$-means $+$ PCA, $k$-means $+$ CA, $k$-means $+$ SA) against the
three-class MinView reference map. The SOM's nine clusters subdivide the
Cenozoic cover and the GAB/CSP sedimentary units into finer spectral groupings
that the reference map does not distinguish, whereas the $k$-means variants
produce coarser four-cluster partitions that more closely resemble the
reference classes visually.}
 \label{fig:model_comparison_maps}
\end{figure*}

\begin{figure*}[htbp!]
 \centering
 \includegraphics[width=\textwidth]{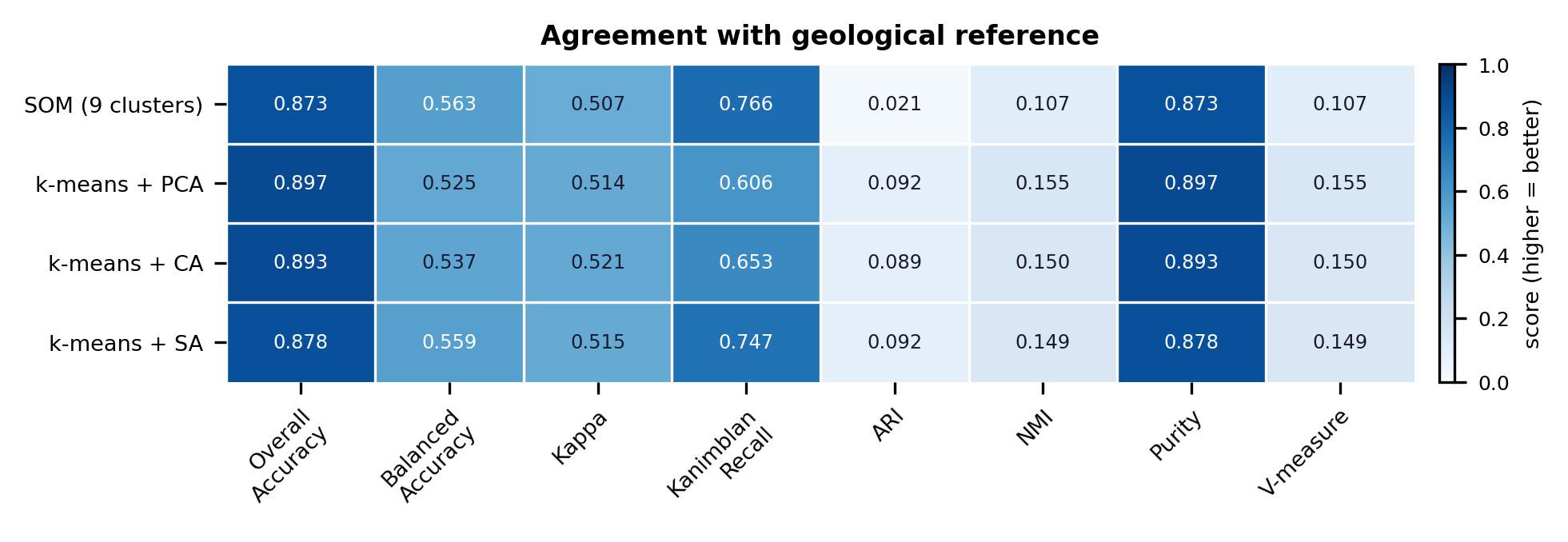}
 \caption{Heatmap of all seven validation metrics from
Table~\ref{tab:main_results} across the four methods, with shading indicating
relative performance within each column. The SOM's advantage is concentrated
in the exploration-relevant columns (balanced accuracy, basement recall),
while the $k$-means variants lead on overall accuracy and the
permutation-invariant indices (ARI, NMI).}
 \label{fig:model_comparison_heatmaps}
\end{figure*}

\begin{figure*}[htbp!]
 \centering
 \includegraphics[width=\textwidth]{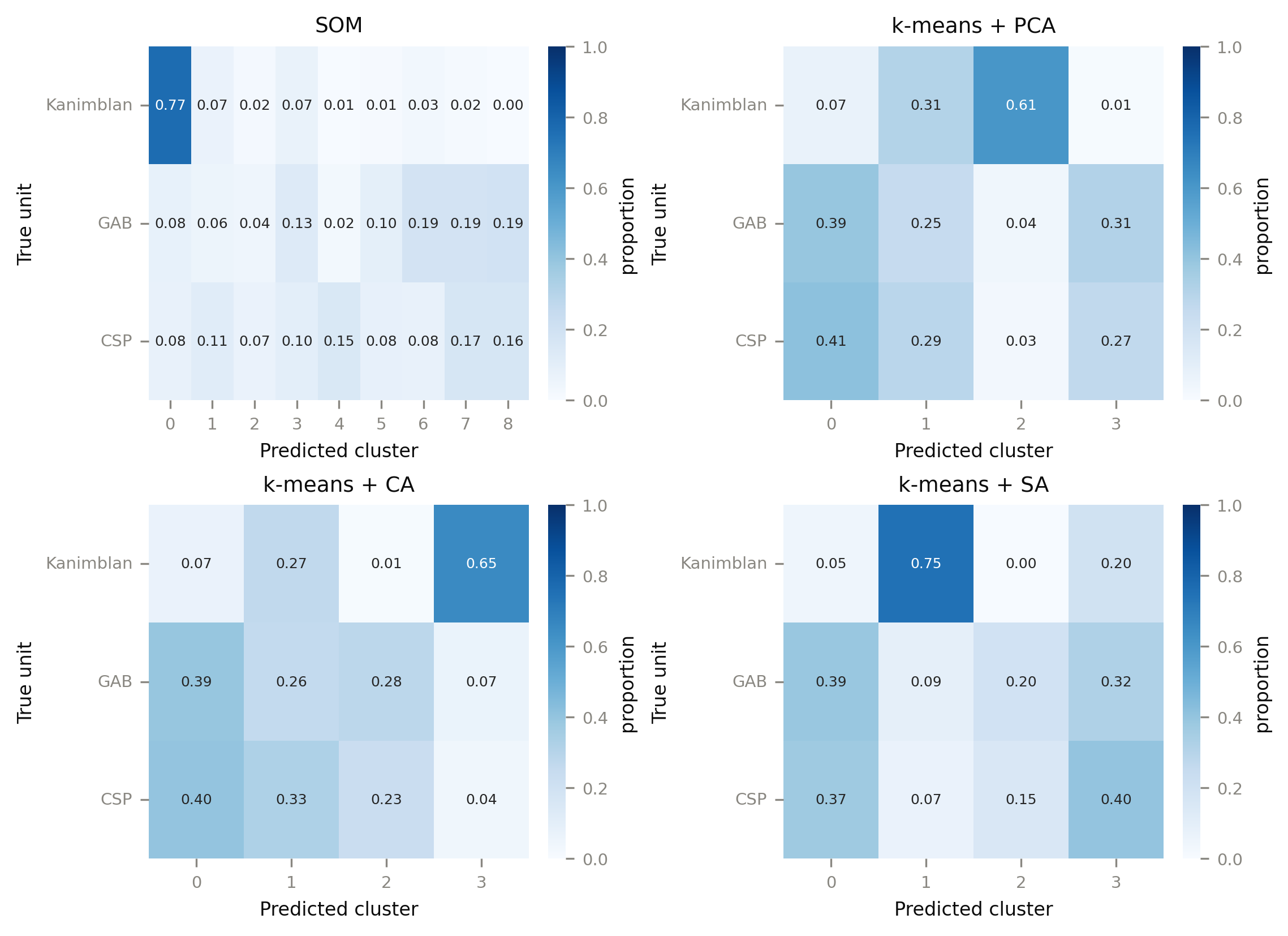}
 \caption{Normalised confusion matrices for all four methods, showing the
proportion of pixels from each MinView reference class (Kanimblan, GAB, CSP)
assigned to each method's predicted clusters after majority-vote assignment.
The Kanimblan row gives basement recall (Table~\ref{tab:main_results});
off-diagonal mass in that row shows which cover unit each method most often
confuses with the metamorphic basement.}
 \label{fig:confusion_matrices}
\end{figure*}

We visualised classification results as false-colour maps with cluster labels overlaid on the study area extent. We compared each method's output qualitatively against the MinView simplified geological map to assess correspondence with known geological units. We calculated and compared cluster distributions (pixel counts and percentages per cluster) across methods to evaluate whether the different approaches identified similar spectral groupings or revealed different aspects of the geological composition. Figures~\ref{fig:som_grid_size_comparison_maps}--\ref{fig:confusion_matrices} present these comparisons, moving from the lattice-size sensitivity analysis that motivated our SOM configuration, through a side-by-side spatial comparison of all four final classification maps, to the metrics heatmap and confusion matrices that ground the quantitative comparison in Section~\ref{subsubsec:quantitative}.

\subsection{Statistical Significance and Stability}
\label{subsec:significance}


\subsubsection{Significance of Pairwise Differences}
\label{subsubsec:mcnemar}
  Table ~\ref{tab:significance}  presents pairwise exact McNemar tests comparing the ability of the four methods to detect the Kanimblan metamorphic basement within the 113,258 pixels labelled basement in the geological reference map. Although we are not explicitly mentioning k-means clustering, all dimensionality reduction methods (PCA, SAE, CAE) use it as a second step.  The analysis focuses on discordant predictions: (b) counts pixels correctly identified as basement by method A but missed by method B, whereas (c) counts pixels recovered by method B but missed by method A. All six pairwise comparisons remain statistically significant after Holm–Bonferroni correction ((p$ < 0.001$)), indicating systematic differences in basement detection across the methods.

The magnitude of these differences varies considerably. The SOM substantially outperforms PCA, recovering 18,131 basement pixels that PCA misses, compared with only two pixels recovered by PCA but missed by the SOM. The SOM also outperforms the canonical autoencoder (CAE), with 12,771 pixels detected exclusively by the SOM versus five detected exclusively by CAE. The difference is smaller relative to the stacked autoencoder (SAE): the SOM recovers 3,050 additional basement pixels, whereas SAE recovers 945 pixels missed by the SOM. This corresponds to a basement-recall advantage of 1.9 percentage points for the SOM (0.766 versus 0.747).

These results provide stronger evidence of the SOM's advantage over PCA and CAE than over SAE. However, statistical significance should not be interpreted as equivalent to practical importance, particularly given the large number of observations and the spatial autocorrelation inherent in remotely sensed imagery. In general, Table  ~\ref{tab:significance} indicates that the SOM provides the strongest basement detection among the evaluated methods, while the relatively small difference from SAE suggests that both approaches warrant consideration for exploration-oriented mapping.

\begin{table}[htbp]
\centering
\caption{Exact McNemar tests on the basement detection decision, restricted to
the 113,258 reference basement pixels. Columns $b$ and $c$ give the number of
pixels correctly identified by method A but not B, and by B but not A,
respectively. All $p$-values are Holm-corrected. 
}
\label{tab:significance}
\begin{tabular}{llcccc}
\hline
\textbf{A} & \textbf{B} & \textbf{Recall A} & \textbf{Recall B} &
\textbf{$b$} & \textbf{$c$} \\
\hline
SOM & PCA & 0.766 & 0.606 & 18{,}131 & 2 \\
SOM & CAE & 0.766 & 0.653 & 12{,}771 & 5 \\
SOM & SAE & 0.766 & 0.747 & 3{,}050 & 945 \\
\hline
CAE & PCA & 0.653 & 0.606 & 5{,}463 & 100 \\
SAE & PCA & 0.747 & 0.606 & 16{,}040 & 16 \\
SAE & CAE & 0.747 & 0.653 & 10{,}698 & 37 \\
\hline
\multicolumn{6}{l}{\footnotesize All comparisons significant at $p < 0.001$
after Holm correction.} \\
\end{tabular}
\end{table}

\subsubsection{Stability Across Random Initialisations}
\label{subsubsec:stability}
Table \ref{tab:stability} evaluates the reproducibility of the clustering results across 30 random initialisations for the SOM, PCA+k-means,  CAE+k-means. The random initialisations include trainable/adjustable parameters (weights and biases and cluster centres). We report the mean silhouette coefficient (and its standard deviation), which indicates the consistency of internal cluster quality. Furthermore, we include partition stability, measured by the mean pairwise adjusted Rand index (ARI) between runs, which quantifies agreement in cluster assignments across initialisations.

We find that three methods exhibit relatively stable silhouette scores, with standard deviations of 0.008 for the SOM, 0.000 for PCA+k-means, and 0.005 for CAE+k-means. PCA+k-means therefore produces the most reproducible silhouette score, while SOM exhibits greater variation in its internal cluster-quality measure. However, partition stability reveals a more substantial difference between the methods. PCA+k-means achieves the highest mean pairwise ARI (0.976), followed by CAE+k-means (0.845), while the SOM records a lower value of 0.588.

The results distinguish consistency in cluster quality from consistency in cluster composition. Although the SOM repeatedly produces broadly comparable silhouette scores, its individual runs assign pixels to less consistent partitions. This behaviour suggests that different initialisations can produce alternative SOM prototype arrangements while maintaining similar overall cluster quality. By contrast, PCA+k-means produces highly consistent partitions across runs, with CAE+k-means occupying an intermediate position.


\begin{table}[t]
\caption{Stability across 30 random initialisations of parameters (weights and biases and cluster centres). The partition stability, measured as the mean pairwise adjusted Rand index (ARI) between seeds, varies considerably. }
\label{tab:stability}
\centering
\begin{tabular}{lcc}
\toprule
Method & Silhouette (mean $\pm$ sd) &   Stability (ARI) \\
\midrule
SOM & $0.186 \pm 0.008$ & 0.588 \\
$k$-means + PCA & $0.310 \pm 0.000$ & 0.976 \\
$k$-means + CA & $0.297 \pm 0.005$ & 0.845 \\
\bottomrule
\end{tabular}
\end{table}

\section{Discussion}
\label{sec:discussion}

\subsection{Summary of Findings}

This study evaluated four unsupervised representation learning strategies for
hyperspectral geological mapping: a SOM operating
directly on the full 219-dimensional spectral space, and $k$-means clustering
applied to   PCA,  CAE, and SAE. The comparison was conducted within a common
preprocessing, spatial refinement, and validation framework. We ensured that the 
methods were compared under the same downstream processing and evaluation
protocol. 

The results demonstrate that the apparent performance of an unsupervised method depends on the evaluation criterion and the geological target of interest. The three dimensionality-reduction pipelines achieved higher overall accuracy (0.879–0.897) than the SOM (0.873) (Table~\ref{tab:main_results}). However, the SOM achieved the highest balanced accuracy (0.563) and Kanimblan basement recall (0.766). This difference is particularly relevant because the Cenozoic sedimentary cover occupies approximately 86\% of the study area. The overall accuracy was strongly influenced by the dominant geological unit and provides limited information about the recovery of the smaller basement unit, which is relevant to the stated reconnaissance objective.

The results also reveal a trade-off between topology preservation, geological discrimination, and reproducibility. The selected SOM configuration achieved a topographic error (TE) of 0.004 while recovering 76.6\% of the reference basement pixels (Table~\ref{tab:sigma_sensitivity}). Nevertheless, its lower partition stability across random initialisations indicates that individual cluster assignments are less reproducible than those produced by PCA+k-means and CAE+k-means. These findings suggest that topology-preserving representation learning is a promising alternative for exploration-oriented mapping, but its practical application requires careful parameter selection, stability assessment, and independent geological validation.

In terms of stability and uncertainty, Table 5 highlights a trade-off between the SOM's stronger basement detection and its lower partition stability. The SOM is valuable for identifying exploration-relevant spectral patterns, but individual cluster boundaries need to be interpreted cautiously. Repeated initialisations, consensus clustering, or ensemble-based mapping could help assess the robustness of prospective areas before field investigation. SAE was excluded from this analysis because of its computational cost, and therefore the stability results should not be generalised to all four methods.

\subsection{Interpretation of Evaluation Metrics and Reference-Map Limitations}
\label{subsec:why_mislead}


A critical consideration for interpreting these results is the nature of the
reference geological map used for validation. The MinView reference consolidates
the study region into three broad geological categories: the Cenozoic
sedimentary province (CSP), Great Australian Basin rocks (GAB), and Kanimblan
Tablelands metamorphic facies. Hyperspectral observations can nevertheless
contain spectral variation within these broad units that is not represented in
the reference map.

This is particularly important for the SOM because its nine neurons can
subdivide a broad reference class into several spectral groups. Such
subdivision is treated as disagreement by permutation-invariant measures such
as ARI and NMI, even though the reference data do not establish that the
additional spectral subdivisions are incorrect. The low ARI and NMI values for
the SOM should therefore be interpreted cautiously. They indicate disagreement
with the level of aggregation in the reference map rather than, by themselves,
proving that the additional SOM structure is geologically meaningful.

Class imbalance introduces a second issue. The Cenozoic cover accounts for
approximately 86\% of the scene, so a method can obtain high overall accuracy
without accurately recovering the much smaller basement unit. Indeed, assigning
every pixel to the dominant cover class would already produce an accuracy of
approximately 0.86. Balanced accuracy and class-specific recall therefore
provide complementary information that is more closely aligned with the stated
exploration objective.

\subsection{Kanimblan Basement Discrimination}
Figure~\ref{fig:goldmap} shows the spatial relationship between the basement
inliers and known gold workings in the study region. This makes delineation of
the Kanimblan basement a relevant reconnaissance objective. Importantly,
however, successful classification of the basement should not be interpreted
as direct prediction of undiscovered gold deposits; rather, it provides a
geological constraint that may assist subsequent exploration targeting.
 
The distinguishing characteristic of the SOM is that representation learning
and competitive clustering occur simultaneously while neighbourhood
relationships are retained on the output lattice.  The sensitivity analysis in Table~\ref{tab:sigma_sensitivity} nevertheless
shows that topology preservation alone does not guarantee useful geological
separation. Increasing the neighbourhood radius reduces topographic error but
can cause the prototypes to converge towards the dominant Cenozoic spectral
signature, resulting in loss of basement recovery. Conversely, the selected
$\sigma=0.5$ configuration retains sufficient prototype independence to
recover the minority basement while maintaining a low topographic error.

\subsection{Implications, Limitations and Future Work}

Previous studies have demonstrated the value of autoencoder-based clustering for geological mapping ~\cite{nagar2024remote}. Raatikainen et al.~\cite{raatikainen2025self}
applied SOM-based analysis to geochemical data for gold exploration, while
Lovelock et al.~\cite{lovelock2025unsupervised} used SOMs for mineral mapping
in a planetary remote-sensing setting. Our study extends that work through a controlled comparison of topology-preserving, linear, and nonlinear representations using terrestrial EnMAP hyperspectral imagery, with evaluation focused on basement recovery, topology preservation, and reproducibility.

For reconnaissance exploration, the findings suggest that representation learning should be selected according to the target geological unit and the intended use of the resulting map. SOM may provide a useful means of identifying spectral patterns associated with mapped basement, but its additional clusters should be treated as candidate subdivisions rather than confirmed geological units. Independent field observations, detailed geological mapping, and mineralogical measurements are required to establish their significance and determine whether they improve exploration targeting.

Our study examines a single EnMAP acquisition and study area, limiting the generalisability of the findings. Validation also relies on a simplified geological reference map, which cannot establish the geological significance of all predicted spectral subdivisions. Furthermore, SOM uses nine neurons, whereas the k-means pipelines use four clusters, introducing differences in partition granularity.

Future work should evaluate the framework across additional geological settings and hyperspectral acquisitions, incorporate detailed geological and mineralogical validation, and examine matched cluster complexities. Consensus or ensemble SOM approaches could also improve partition stability. Finally, independent evaluation against known mineral occurrences is necessary to determine whether the observed improvements in basement discrimination translate into practical benefits for mineral exploration.

\section{Conclusions}

This study presented a comparative framework for unsupervised representation learning in hyperspectral geological mapping using EnMAP imagery from the Tibooburra gold district, New South Wales, Australia. We compared a Self-Organising Map (SOM) with k-means clustering applied to PCA, canonical autoencoder, and stacked autoencoder representations.

The results demonstrate that evaluation criteria strongly influence the interpretation of model performance. Although the dimensionality-reduction approaches achieved higher overall accuracy, the SOM obtained the highest balanced accuracy (0.563) and Kanimblan basement recall (0.766), while maintaining a low topographic error (0.0038). These findings highlight the potential of topology-preserving representation learning for reconnaissance mapping of exploration-relevant geological units. However, the SOM's lower partition stability indicates that further attention to reproducibility is necessary. The principal methodological finding is therefore not that the SOM is
universally superior to dimensionality-reduction-based clustering, but that the
choice of validation strategy can materially change the interpretation of
model performance. In reconnaissance exploration, where the target geological
unit may occupy a small proportion of the scene, overall accuracy can be
dominated by the areally extensive background geology.

The study also demonstrates that high overall accuracy and effective topology preservation do not necessarily guarantee reliable discrimination of a target geological unit. The simplified geological reference map limits the interpretation of additional spectral clusters, and the observed basement-detection performance does not establish direct prediction of gold mineralisation. Future work should validate the framework across additional geological settings and hyperspectral acquisitions, incorporate detailed geological and mineralogical observations, and investigate consensus-based approaches to improve stability. These developments will help establish the practical value of unsupervised representation learning for mineral exploration.

\section*{Code and Data Availability}

 We provide open-source Python code and data via a GitHub repository: \href{https://github.com/sydney-machine-learning/remotesensing-SOM}{GitHub Repository: https://github.com/sydney-machine-learning/remotesensing-SOM}.
 
\bibliographystyle{elsarticle-num-names} 
\bibliography{cas-refs}

@article{elomairi2023lithological,
  author  = {El-Omairi, Mohamed Ali and El Garouani, Abdelkader},
  title   = {A review on advancements in lithological mapping utilizing machine learning algorithms and remote sensing data},
  journal = {Heliyon},
  volume  = {9},
  number  = {9},
  pages   = {e20168},
  year    = {2023},
  doi     = {10.1016/j.heliyon.2023.e20168}
}

@article{farahbakhsh2026evaluation,
  title   = {Evaluation of Clustering Methods for Segmentation of Hyperspectral Remote Sensing Data},
  author  = {Farahbakhsh, Ehsan and Sharma, Pulkit and Agrawal, Aman and Chandra, Rohitash},
  year    = {2026},
  doi     = {10.21203/rs.3.rs-10413878/v1},
  journal = {Research Square},
  note    = {Preprint}
}

@article{peygambhari2021hyperspectral,
  author  = {Peyghambari, Sima and Zhang, Yun},
  title   = {Hyperspectral remote sensing in lithological mapping, mineral exploration, and environmental geology: An updated review},
  journal = {Journal of Applied Remote Sensing},
  volume  = {15},
  number  = {3},
  pages   = {031501},
  year    = {2021},
  doi     = {10.1117/1.JRS.15.031501}
}

@article{hajaj2024hyperspectral,
  author  = {Hajaj, Soufiane and El Harti, Abderrazak and Pour, Amin Beiranvand and Jellouli, Amine and Adiri, Zakaria and Hashim, Mazlan},
  title   = {A review on hyperspectral imagery application for lithological mapping and mineral prospecting: Machine learning techniques and future prospects},
  journal = {Remote Sensing Applications: Society and Environment},
  volume  = {35},
  pages   = {101218},
  year    = {2024},
  doi     = {10.1016/j.rsase.2024.101218}
}

@article{asadzadeh2025enmap,
  author  = {Asadzadeh, Saeid and Chabrillat, Sabine},
  title   = {Leveraging {EnMAP} hyperspectral data for mineral exploration: Examples from different deposit types},
  journal = {Ore Geology Reviews},
  volume  = {186},
  pages   = {106912},
  year    = {2025},
  doi     = {10.1016/j.oregeorev.2025.106912}
}

@article{sorrentino2026hyperspectral,
  author  = {Sorrentino, Anna and Asadzadeh, Saeid and Camanni, Giovanni and Carotenuto, Francesco and Chabrillat, Sabine and Gleeson, Sarah A. and Balassone, Giuseppina and Mondillo, Nicola},
  title   = {Hyperspectral remote sensing study of the structurally-controlled {Zn} mineralization in the {Flinders Ranges}, {South Australia}},
  journal = {Mineralium Deposita},
  volume  = {61},
  number  = {3},
  pages   = {699--726},
  year    = {2026},
  doi     = {10.1007/s00126-025-01407-2}
}

@article{afifi2024tinto,
  author  = {Afifi, Ahmed J. and Thiele, Samuel T. and Rizaldy, Aldino and Lorenz, Sandra and Ghamisi, Pedram and Tolosana-Delgado, Raimon and Kirsch, Moritz and Gloaguen, Richard and Heizmann, Michael},
  title   = {Tinto: Multisensor Benchmark for 3-D Hyperspectral Point Cloud Segmentation in the Geosciences},
  journal = {IEEE Transactions on Geoscience and Remote Sensing},
  volume  = {62},
  pages   = {1--15},
  year    = {2024},
  doi     = {10.1109/TGRS.2023.3340293}
}

@article{elomairi2026satellite,
  author  = {El-Omairi, Mohamed Ali and El Garouani, Abdelkader},
  title   = {Satellite based lithological mapping: A review of sensors, methods, and emerging machine-learning approaches},
  journal = {International Journal of Applied Earth Observation and Geoinformation},
  volume  = {149},
  pages   = {105309},
  year    = {2026}
}

@article{lee2026ai,
  author  = {Lee, Sanghoon and Moon, Inhye},
  title   = {Recent advances and future perspectives of {AI}-based mineral exploration: A review of machine learning, deep learning, and geologically informed approaches},
  journal = {Minerals},
  volume  = {16},
  number  = {6},
  pages   = {584},
  year    = {2026},
  doi     = {10.3390/min16060584}
}

@article{yuan2026systematic,
  author  = {Yuan, Manbin and Li, Qingting and Zhang, Bing and Pan, Jie and Gao, Lianru and Jing, Linhai and Lu, Linlin},
  title   = {A systematic review of deep learning methods for mineral exploration using multisource geoscience data (2018--2025)},
  journal = {International Journal of Applied Earth Observation and Geoinformation},
  volume  = {149},
  pages   = {105254},
  year    = {2026},
  doi     = {10.1016/j.jag.2026.105254}
}

@article{pal2024deep,
  author  = {Pal, Mahesh},
  title   = {Deep learning algorithms for hyperspectral remote sensing classifications: An applied review},
  journal = {International Journal of Remote Sensing},
  volume  = {45},
  number  = {2},
  pages   = {451--491},
  year    = {2024},
  doi     = {10.1080/01431161.2023.2297178}
}

@article{song2025deep,
  author  = {Song, Y. and Zhang, J. and Liu, Z. and Xu, Y. and Quan, S. and Sun, L. and Bi, J. and Wang, X.},
  title   = {Deep learning for hyperspectral image classification: A comprehensive review and future predictions},
  journal = {Information Fusion},
  volume  = {123},
  pages   = {103285},
  year    = {2025},
  doi     = {10.1016/j.inffus.2025.103285}
}

@article{peyghambhari2025deep,
  author  = {Peyghambari, Sima and Zhang, Yun},
  title   = {Deep hyperspectral clustering using attention-enhanced {3D-2D} convolutional autoencoder for mineral mapping},
  journal = {Remote Sensing Applications: Society and Environment},
  volume  = {39},
  pages   = {101700},
  year    = {2025},
  doi     = {10.1016/j.rsase.2025.101700}
}

@book{maltman2012geological,
  title     = {Geological maps: an introduction},
  author    = {Maltman, Alex},
  year      = {2012},
  publisher = {Springer Science \& Business Media}
}

@article{berahmand2024autoencoders,
  title     = {Autoencoders and their applications in machine learning: a survey},
  author    = {Berahmand, Kamal and Daneshfar, Fatemeh and Salehi, Elaheh Sadat and Li, Yuefeng and Xu, Yue},
  journal   = {Artificial intelligence review},
  volume    = {57},
  number    = {2},
  pages     = {28},
  year      = {2024},
  publisher = {Springer}
}

@article{bengio2013representation,
  title     = {Representation learning: A review and new perspectives},
  author    = {Bengio, Yoshua and Courville, Aaron and Vincent, Pascal},
  journal   = {IEEE transactions on pattern analysis and machine intelligence},
  volume    = {35},
  number    = {8},
  pages     = {1798--1828},
  year      = {2013},
  publisher = {IEEE}
}

@article{davies1979cluster,
  title     = {A cluster separation measure},
  author    = {Davies, David L. and Bouldin, Donald W.},
  journal   = {IEEE Transactions on Pattern Analysis and Machine Intelligence},
  volume    = {PAMI-1},
  number    = {2},
  pages     = {224--227},
  year      = {1979},
  publisher = {IEEE},
  doi       = {10.1109/TPAMI.1979.4766909}
}

@article{liang2017remote,
  title     = {Remote sensing image classification based on stacked denoising autoencoder},
  author    = {Liang, Peng and Shi, Wenzhong and Zhang, Xiaokang},
  journal   = {Remote Sensing},
  volume    = {10},
  number    = {1},
  pages     = {16},
  year      = {2017},
  publisher = {MDPI}
}

@article{li2016stacked,
  title     = {Stacked Autoencoder-based deep learning for remote-sensing image classification: a case study of African land-cover mapping},
  author    = {Li, Weijia and Fu, Haohuan and Yu, Le and Gong, Peng and Feng, Duole and Li, Congcong and Clinton, Nicholas},
  journal   = {International journal of remote sensing},
  volume    = {37},
  number    = {23},
  pages     = {5632--5646},
  year      = {2016},
  publisher = {Taylor \& Francis}
}

@book{ostaficzuk2005current,
  title     = {The Current Role of Geological Mapping in Geosciences: Proceedings of the NATO Advanced Research Workshop on Innovative Applications of GIS in Geological Cartography, Kazimierz Dolny, Poland, 24-26 November 2003},
  author    = {Ostaficzuk, Stanislaw R},
  volume    = {56},
  year      = {2005},
  publisher = {Springer Science \& Business Media}
}

@mastersthesis{mekonnen2008geological,
  title   = {Geological and Mineral Potential Mapping by Geoscience Data Integration},
  author  = {Mekonnen, Sentayehu Zewdie},
  year    = {2008},
  school  = {International Institute for Geo-Information Science and Earth Observation (ITC)},
  address = {Enschede, The Netherlands},
  type    = {MSc thesis}
}

@article{richard1999geologic,
  title   = {Geologic concept modelling, with examples for lithology and some other basic geoscience features},
  author  = {Richard, Stephen M},
  journal = {Digital Mapping Techniques Proceedings 1999},
  pages   = {59--76},
  year    = {1999}
}

@book{dearman2013engineering,
  title     = {Engineering geological mapping},
  author    = {Dearman, William Robert},
  year      = {2013},
  publisher = {Elsevier}
}

@article{dearman1974engineering,
  title     = {Engineering geological mapping for civil engineering practice in the United Kingdom},
  author    = {Dearman, William Robert and Fookes, Peter George},
  journal   = {Quarterly Journal of Engineering Geology and Hydrogeology},
  volume    = {7},
  number    = {3},
  pages     = {223--256},
  year      = {1974},
  publisher = {The Geological Society of London}
}

@article{griffiths2001engineering,
  title   = {Engineering geological mapping},
  author  = {Griffiths, J. S.},
  journal = {Geological Society, London, Engineering Geology Special Publications},
  volume  = {18},
  number  = {1},
  pages   = {39--42},
  year    = {2001},
  doi     = {10.1144/GSL.ENG.2001.018.01.06}
}

@incollection{brimhall2005role,
  title     = {The role of geologic mapping in mineral exploration},
  author    = {Brimhall, George H. and Dilles, John H. and Proffett, John M.},
  booktitle = {Wealth Creation in the Minerals Industry: Integrating Science, Business, and Education},
  editor    = {Doggett, M. D. and Parry, J. R.},
  series    = {Special Publication},
  volume    = {12},
  pages     = {221--241},
  publisher = {Society of Economic Geologists},
  year      = {2005},
  doi       = {10.5382/SP.12.11}
}

@book{marjoribanks2010geological,
  title     = {Geological methods in mineral exploration and mining},
  author    = {Marjoribanks, Roger},
  year      = {2010},
  publisher = {Springer Science \& Business Media}
}

@article{yu2012towards,
  title     = {Towards automatic lithological classification from remote sensing data using support vector machines},
  author    = {Yu, Le and Porwal, Alok and Holden, Eun-Jung and Dentith, Michael C},
  journal   = {Computers \& Geosciences},
  volume    = {45},
  pages     = {229--239},
  year      = {2012},
  publisher = {Elsevier}
}

@article{nagar2024remote,
  title     = {Remote sensing framework for geological mapping via stacked autoencoders and clustering},
  author    = {Nagar, Sandeep and Farahbakhsh, Ehsan and Awange, Joseph and Chandra, Rohitash},
  journal   = {Advances in Space Research},
  volume    = {74},
  number    = {10},
  pages     = {4502--4516},
  year      = {2024},
  publisher = {Elsevier}
}

@misc{bishop2018geological,
  title     = {Geological remote sensing},
  author    = {Bishop, Charlotte and Rivard, Benoit and de Souza Filho, Carlos and van der Meer, Freek},
  journal   = {International journal of applied earth observation and geoinformation},
  volume    = {64},
  pages     = {267--274},
  year      = {2018},
  publisher = {Elsevier}
}

@article{jooshaki2021systematic,
  title     = {A systematic review on the application of machine learning in exploiting mineralogical data in mining and mineral industry},
  author    = {Jooshaki, Mohammad and Nad, Alona and Michaux, Simon},
  journal   = {Minerals},
  volume    = {11},
  number    = {8},
  pages     = {816},
  year      = {2021},
  publisher = {MDPI}
}

@article{sarparandeh2016application,
  title     = {Application of self-organizing map for exploration of REEs' deposition},
  author    = {Sarparandeh, Mohammadali and Hezarkhani, Ardeshir and others},
  journal   = {Open Journal of Geology},
  volume    = {6},
  number    = {7},
  pages     = {571},
  year      = {2016},
  publisher = {Scientific Research Publishing}
}

@article{shirmard2022review,
  title     = {A review of machine learning in processing remote sensing data for mineral exploration},
  author    = {Shirmard, Hojat and Farahbakhsh, Ehsan and M{\"u}ller, R. Dietmar and Chandra, Rohitash},
  journal   = {Remote Sensing of Environment},
  volume    = {268},
  pages     = {112750},
  year      = {2022},
  publisher = {Elsevier}
}

@inproceedings{fabris2006comparison,
  title     = {A comparison of geochemical exploration techniques at prospects in the Curnamona Province},
  author    = {Fabris, AJ and Keeling, JL and Fidler, RW},
  booktitle = {Korsh RJ \& BARNES RG (compilers) Broken Hill Exploration Initiative: Abstracts for the September 2006 Conference, Geoscience Australia, Record},
  volume    = {21},
  pages     = {46--49},
  year      = {2006}
}

@misc{lemetibooburra,
  author       = {C. R. Lawrie},
  title        = {Tibooburra--Milparinka inliers, northwestern New South Wales: Regolith and landscape evolution field sites},
  howpublished = {CRC LEME (Cooperative Research Centre for Landscape Environments and Mineral Exploration)},
  year         = {2006}
}

@article{kohonen2002self,
  title     = {The self-organizing map},
  author    = {Kohonen, Teuvo},
  journal   = {Proceedings of the IEEE},
  volume    = {78},
  number    = {9},
  pages     = {1464--1480},
  year      = {2002},
  publisher = {IEEE}
}

@article{guanter2015enmap,
  title   = {The EnMAP Spaceborne Imaging Spectroscopy Mission for Earth Observation},
  author  = {Guanter, Luis and others},
  journal = {Remote Sensing},
  volume  = {7},
  number  = {7},
  pages   = {8830--8857},
  year    = {2015},
  doi     = {10.3390/rs70708830}
}

@mastersthesis{iranzad2013hyperspectral,
  title   = {Hyperspectral Mineral Identification Using SVM and SOM},
  author  = {Iranzad, Arash},
  school  = {Brock University},
  address = {St. Catharines, Ontario, Canada},
  type    = {Master of Science thesis},
  year    = {2013}
}

@article{lovelock2025unsupervised,
  title     = {Unsupervised Machine Learning Framework for Identification of Spatial Distribution of Minerals on Mars},
  author    = {Lovelock, Tejay and Chandra, Rohitash},
  journal   = {Remote Sensing},
  volume    = {17},
  number    = {21},
  pages     = {3578},
  year      = {2025},
  publisher = {MDPI}
}

@article{raatikainen2025self,
  title     = {Self-organizing map modelling and prospectivity mapping of surface geochemical data in Au and multi-metal mineral exploration: example from northern Finland},
  author    = {Raatikainen, Markus and Sarala, Pertti and Ranta, Jukka-Pekka},
  journal   = {Geochemistry: Exploration, Environment, Analysis},
  volume    = {25},
  number    = {1},
  pages     = {geochem2024--055},
  year      = {2025},
  publisher = {The Geological Society of London}
}

@inproceedings{kiviluoto1996topology,
  title        = {Topology preservation in self-organizing maps},
  author       = {Kiviluoto, Kimmo},
  booktitle    = {Proceedings of International Conference on Neural Networks},
  volume       = {1},
  pages        = {294--299},
  year         = {1996},
  organization = {IEEE}
}

@article{jolliffe2016principal,
  title     = {Principal component analysis: a review and recent developments},
  author    = {Jolliffe, Ian T and Cadima, Jorge},
  journal   = {Philosophical Transactions of the Royal Society A},
  volume    = {374},
  number    = {2065},
  pages     = {20150202},
  year      = {2016},
  publisher = {The Royal Society}
}

\appendix
\section{SOM Training Code}
\label{app:som_code}

Section~\ref{subsubsec:som_algo} gives the full derivation of the SOM update
rule (winner selection, neighbourhood function and learning-rate/radius
decay), so we do not repeat it here.
Listing~\ref{lst:appendix_som} shows a minimal illustrative
implementation, using a synthetic RGB image, of the initialisation and
normalisation steps preceding SOM training.

\begin{listing}[H]
\caption{Illustrative Python code for SOM initialisation and normalisation}
\label{lst:appendix_som}
\begin{lstlisting}[language=Python]
# Load the rock image
img = Image.open('Rock.jpg')
img_array = np.array(img)

# Reshape image data for SOM training
# Convert from (height, width, 3) to (n_samples, 3)
# where n = height * width
height, width, channels = img_array.shape
pixels = img_array.reshape(-1, 3) 
# Flatten to (n_pixels, 3)
n_samples = pixels.shape[0]

# Normalize pixel values to [0, 1] range
pixels_normalized = pixels / 255.0

# Initialize learning parameters
alpha_0 = 0.5 
# Initial learning rate (typically 0.1 to 1.0)
sigma_0 = 1.5 # Initial neighborhood radius
n_iterations = 1000 # T_max

# Initialize the SOM with random weights
som = MiniSom(x=som_rows, y=som_cols, input_len=3, 
 sigma=sigma_0, learning_rate=alpha_0,
 neighborhood_function='gaussian', 
 # Gaussian neighborhood function
 random_seed=42)
\end{lstlisting}
\end{listing}

\section{External Validation Metrics}

To assess correspondence with known geological units, we compared cluster labels against the MinView simplified geological map after spatial co-registration. We calculated the following metrics:
\paragraph{Cluster-to-class assignment}
\label{par:cluster_assignment}
Overall accuracy, Cohen's $\kappa$ and per-class recall require the predicted
and reference labels to share a common symbol set. Cluster indices that unsupervised methods produce are arbitrary and bear no intrinsic correspondence to
reference class codes, so we cannot compute these metrics on raw cluster
indices. We therefore assign each cluster to the reference class with which
it overlaps most, following the standard cluster-then-label procedure for
accuracy assessment of unsupervised classifications. The assignment is
many-to-one, permitting several clusters to map to a single reference class
where a method resolves sub-class structure that the reference does not
distinguish. We compute metrics that are invariant to label permutation,
namely the adjusted Rand index and normalised mutual information, on the raw
cluster indices without assignment.

\paragraph{Adjusted Rand Index (ARI)}
The ARI measures the similarity between two clusterings, corrected for chance:
\begin{equation}
\text{ARI} = \frac{\sum_{ij}\binom{n_{ij}}{2} - [\sum_i\binom{a_i}{2}\sum_j\binom{b_j}{2}]/\binom{n}{2}}{\frac{1}{2}[\sum_i\binom{a_i}{2}+\sum_j\binom{b_j}{2}] - [\sum_i\binom{a_i}{2}\sum_j\binom{b_j}{2}]/\binom{n}{2}}
\end{equation}
where $n_{ij}$ is the number of samples in both cluster $i$ and class $j$. Values range from -1 to 1, with 1 indicating perfect agreement.

\paragraph{Normalized Mutual Information (NMI)}
NMI quantifies the mutual dependence between predicted clusters and true geological classes:
\begin{equation}
\text{NMI} = \frac{2 \times I(C;K)}{H(C) + H(K)}
\end{equation}
where $I(C;K)$ is mutual information, and $H(C)$ and $H(K)$ are entropies of the clusterings. Values range from 0 to 1, with higher values indicating better agreement.

\paragraph{Cohen's Kappa ($\kappa$)} 
Cohen's kappa measures inter-rater agreement, correcting for chance agreement:
\begin{equation}
\kappa = \frac{p_o - p_e}{1 - p_e}
\end{equation}
where $p_o$ is observed agreement and $p_e$ is expected agreement by chance.
\paragraph{Balanced accuracy}
The reference classes are strongly imbalanced, with Cenozoic cover accounting
for 86\% of mapped pixels. This unit consequently dominates overall accuracy:
a classifier assigning every pixel to the cover class would attain an
accuracy of 0.86 whilst providing no exploration value whatsoever. We therefore
also report balanced accuracy, defined as the mean of the per-class recalls,
\begin{equation}
\text{Balanced Accuracy} = \frac{1}{|C|}\sum_{c \in C}
\frac{\mathrm{TP}_c}{\mathrm{TP}_c + \mathrm{FN}_c}
\end{equation}
where $C$ is the set of reference classes, and $\mathrm{TP}_c$ and
$\mathrm{FN}_c$ are the true positives and false negatives for class $c$. This
weights each geological unit equally irrespective of its areal extent, and is
therefore better aligned with the exploration objective, in which the unit of
interest is volumetrically minor. We additionally report per-class recall for
the metamorphic basement unit, which is the primary target of the
classification.

\section{Implementation Details and Hyperparameter Configuration}
\label{app:implementation}

This appendix summarises the implementation details, model architectures,
hyperparameter settings and experimental configurations that we use throughout the
unified comparative representation learning framework. We provide this
appendix to facilitate reproducibility while allowing the main manuscript to
focus on the methodological framework and comparative analysis. Unless otherwise stated, we fixed all hyperparameters and experimental
settings throughout the study to ensure fair and consistent comparisons between the
topology-preserving, linear and nonlinear representation learning methods.

Table~\ref{tab:method_summary} provides an overview of the representation
learning methods we investigate in this study. The methods differ primarily in
their representation learning strategy while sharing a common preprocessing,
post-processing and evaluation pipeline.

\begin{table*}[!ht]
\centering
\caption{Summary of the representation learning methods.}
\label{tab:method_summary}
\small
\begin{tabular}{p{4cm}cccc}
\toprule
Configuration & SOM & PCA & CAE & SAE \\
\midrule
Learning paradigm &
Topology-preserving &
Linear &
Nonlinear &
Hierarchical nonlinear \\

Representation learning &
Competitive learning &
Eigen decomposition &
Encoder--decoder &
Stacked encoder--decoder \\

Input dimension &
219 &
219 &
219 &
219 \\

Output representation &
9 prototype neurons &
10 principal components &
2-D latent representation &
2-D latent representation \\

Dimensionality reduction &
No &
Yes &
Yes &
Yes \\

Clustering strategy &
Intrinsic clustering &
$k$-means &
$k$-means &
$k$-means \\

Topology preservation &
Yes &
No &
No &
No \\

Software &
MiniSom &
scikit-learn &
TensorFlow/Keras &
TensorFlow/Keras \\

\bottomrule
\end{tabular}
\end{table*}


Table~\ref{tab:training_summary} summarises the principal optimisation and
training hyperparameters that each method uses. A dash (``--'') denotes
parameters that are not applicable to a particular method.

\begin{table*}[!ht]
\centering
\caption{Training and optimisation hyperparameters.}
\label{tab:training_summary}
\small
\begin{tabular}{p{4cm}cccc}
\toprule
Parameter & SOM & PCA & CAE & SAE \\
\midrule

Learning algorithm &
Competitive learning &
Eigen decomposition &
Backpropagation &
Layer-wise backpropagation \\

Learning rate &
0.10 &
-- &
$1\times10^{-3}$ &
$1\times10^{-3}$ \\

Optimiser &
-- &
-- &
Adam &
Adam \\

Loss function &
-- &
-- &
MSE + $L_1$ regularisation &
MSE + $L_1$ regularisation \\

Hidden activation &
Gaussian neighbourhood &
-- &
SELU &
SELU \\

Output activation &
-- &
-- &
Sigmoid &
Sigmoid \\

Grid size &
$3\times3$ &
-- &
-- &
-- \\

Neighbourhood radius ($\sigma$) &
0.5 &
-- &
-- &
-- \\

Latent dimension &
-- &
10 &
2 &
2 \\

Epochs &
1 &
-- &
50 &
50 per stage \\

Batch size &
All pixels &
-- &
2048 &
2048 \\

Random seed &
42 &
42 &
42 &
42 \\

\bottomrule
\end{tabular}
\end{table*}


To ensure a fair comparison, we adopted identical preprocessing, clustering,
post-processing and evaluation procedures for all representation
learning methods. Table~\ref{tab:common_settings} summarises the common
experimental settings.

\begin{table*}[!ht]
\centering
\caption{Common experimental configuration.}
\label{tab:common_settings}
\small
\begin{tabular}{ll}
\toprule
Configuration & Value \\
\midrule

Dataset &
Radiometrically corrected EnMAP hyperspectral image \\

Input features &
219 spectral bands \\

Valid observations &
1,044,103 pixels \\

Preprocessing &
Band selection, noise removal and spectral normalisation \\

Spatial refinement &
Majority filter ($7\times7$ window) \\

Filtering implementation &
SciPy \texttt{generic\_filter} \\

Clustering algorithm &
scikit-learn $k$-means \\

Cluster initialisation &
k-means++ \\

Number of clusters &
4 \\

Maximum iterations &
300 \\

Number of initialisations ($n_{init}$) &
20 \\

Distance metric &
Euclidean \\

Internal evaluation &
Davies--Bouldin Index, Silhouette Score, Quantisation Error,
Topographic Error \\

External evaluation &
Adjusted Rand Index, Normalised Mutual Information,
Balanced Accuracy, Cohen's $\kappa$ \\

Statistical comparison &
Exact McNemar test with Holm correction \\

Programming language &
Python 3.x \\

Computing platform &
CPU workstation \\

\bottomrule
\end{tabular}
\end{table*}


The remaining figures and tables in this appendix provide supplementary
implementation details and supporting experimental evidence. These include
the SOM topology and parameter sensitivity analysis, PCA cumulative explained
variance, canonical and stacked autoencoder architectures, the elbow analysis
used for cluster selection, and additional prospectivity maps and statistical
comparisons. These supplementary materials support the reproducibility of the
proposed framework without interrupting the flow of the main manuscript.

\begin{table}[htbp]
\centering
\caption{Canonical autoencoder architecture. The encoder compresses the
219-band spectrum through two hidden layers to a 2-dimensional latent
bottleneck, to which we apply $k$-means clustering; the decoder mirrors this
structure to reconstruct the spectrum, with a sigmoid output activation
constraining reconstructed reflectance to $[0,1]$.}
\label{tab:ca_architecture}
\begin{tabular}{lccc}
\hline
\textbf{Layer} & \textbf{Role} & \textbf{Units} & \textbf{Activation} \\
\hline
Input & -- & 219 & -- \\
Hidden 1 & Encoder & 6 & SELU \\
Hidden 2 & Encoder & 4 & SELU \\
Latent & Bottleneck & 2 & SELU \\
Hidden 2 & Decoder & 4 & SELU \\
Hidden 1 & Decoder & 6 & SELU \\
Output & -- & 219 & Sigmoid \\
\hline
\end{tabular}
\end{table}

\begin{table*}[htbp]
\centering
\caption{Stacked autoencoder architecture. Each of the three stages is an
independent encoder--decoder pair with a 2-dimensional latent bottleneck. We
train Stage 2 on the concatenation of Stage 1's reconstruction with the
original spectrum ($219+219=438$ dimensions); we train Stage 3 on the
concatenation of Stage 2's 5-unit intermediate encoding with Stage 2's own
input ($5+438=443$ dimensions). We pass the final 2-dimensional latent
representation from Stage 3 to $k$-means clustering.}
\label{tab:sa_architecture}
\begin{tabular}{lccccc}
\hline
\textbf{Stage} & \textbf{Input dim.} & \textbf{Encoder layers} &
\textbf{Latent} & \textbf{Decoder layers} & \textbf{Output dim.} \\
\hline
1 & 219 & 6, 4 & 2 & 4, 6 & 219 \\
2 & 438 & 10, 5 & 2 & 5, 10 & 438 \\
3 & 443 & 15, 10, 5 & 2 & 5, 10, 15 & 443 \\
\hline
\end{tabular}
\end{table*}

\subsubsection{Autoencoder Training Performance}
\begin{figure}[htbp!]
 \centering
 \includegraphics[width=0.5\textwidth]{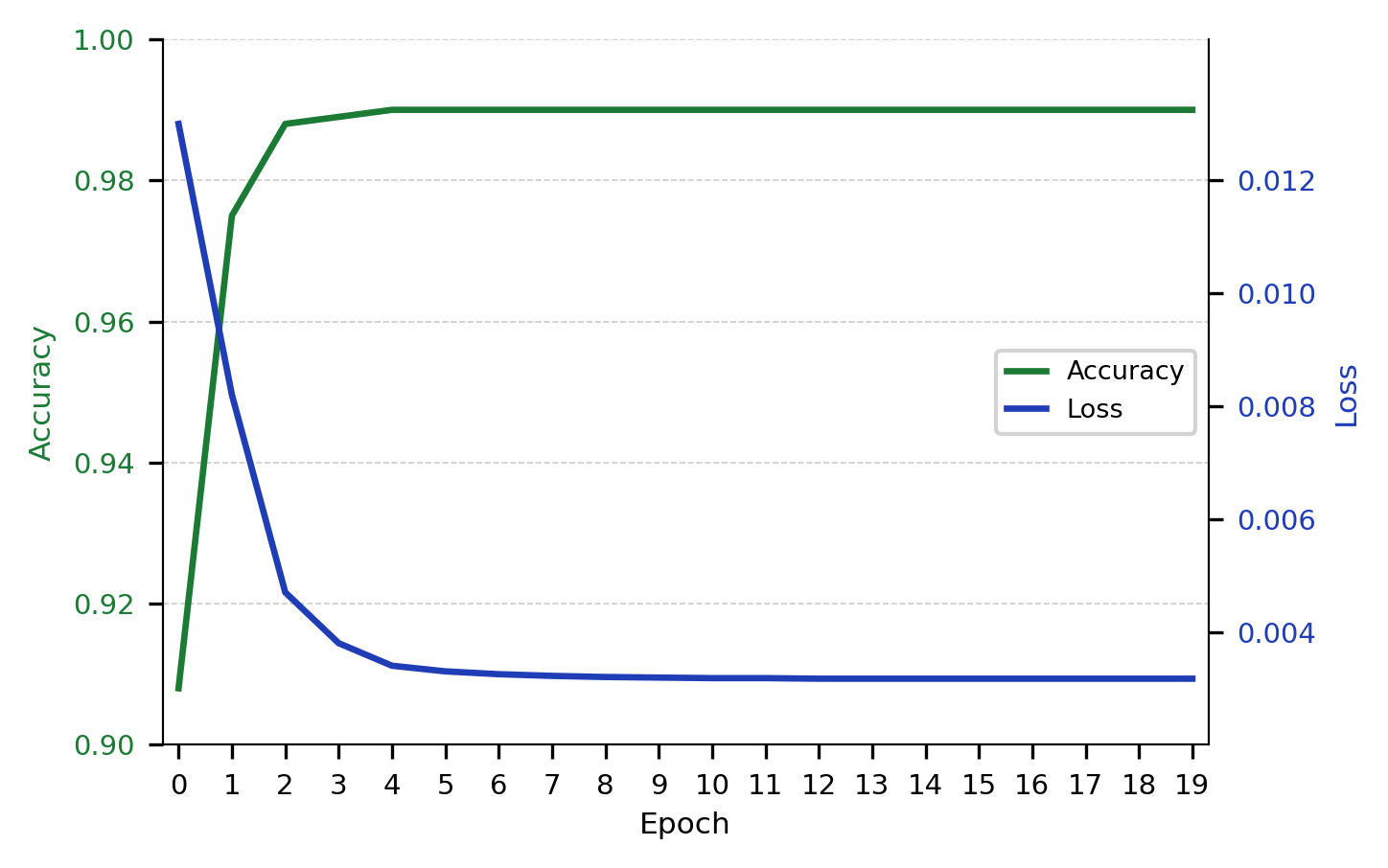}
 \caption{Canonical autoencoder training history over 20 epochs, showing
reconstruction loss (MSE) and pixel-wise reconstruction accuracy for the
encoder--decoder pair illustrated in Table~\ref{tab:ca_architecture}.}
 \label{fig:ca_training}
\end{figure}

The canonical autoencoder (219 to 6 to 4 to 2 architecture; Table~\ref{tab:ca_architecture}) compressed the hyperspectral data into a 2-dimensional latent space over 20 training epochs. Figure~\ref{fig:ca_training} shows the training history, tracking both reconstruction loss and accuracy.

The 2-dimensional latent representation spanned a range from 0 to 10.578, indicating a spread-out embedding in which distinct spectral signatures occupy separable regions of the latent space, a prerequisite for the subsequent $k$-means step to recover meaningful clusters.

\subsubsection{Hierarchical Training Performance}
\begin{figure}[h]
 \centering
 \includegraphics[width=0.5\textwidth]{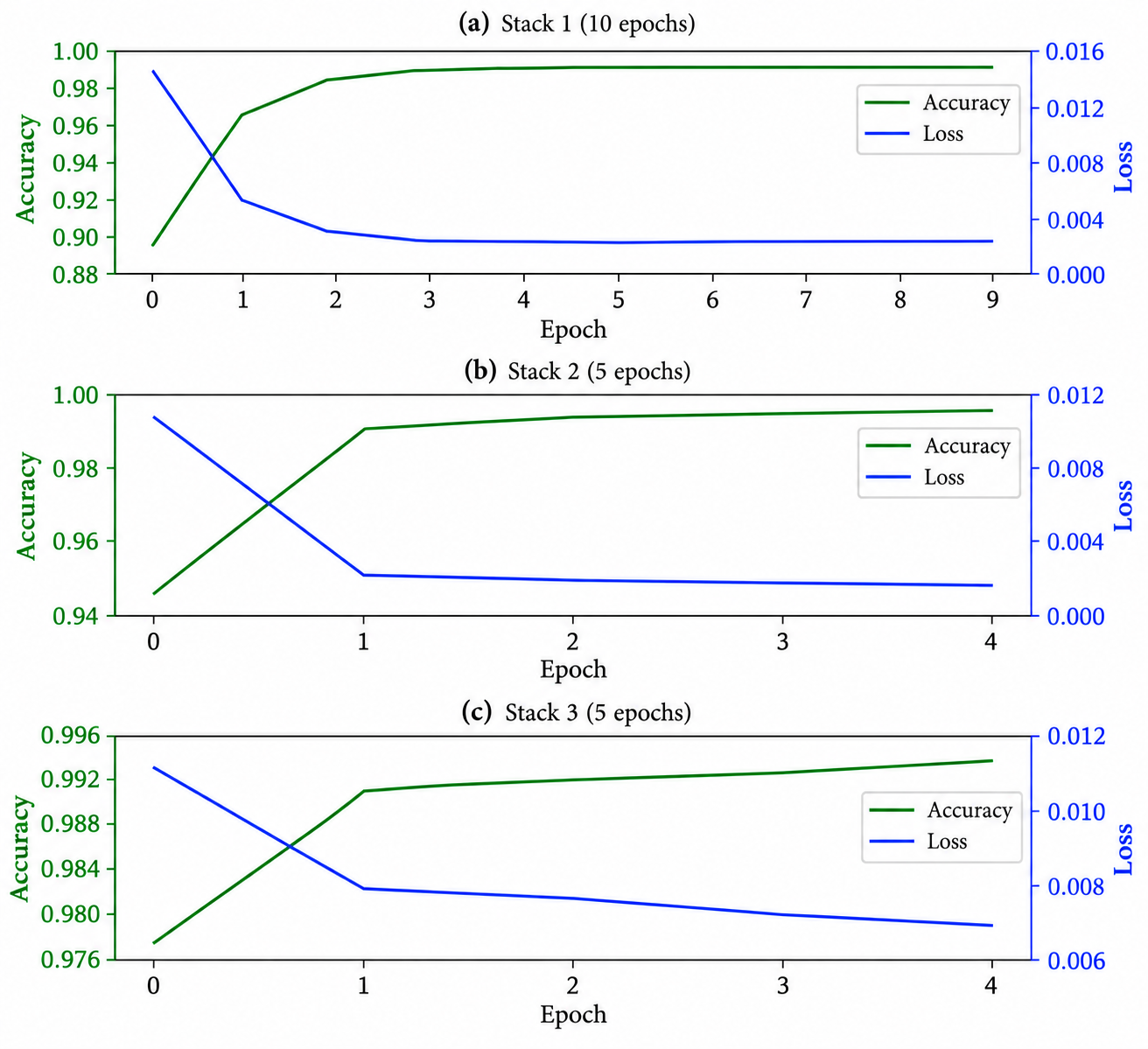}
 \caption{Training history for the three cascaded autoencoders comprising the
stacked autoencoder (Table~\ref{tab:sa_architecture}), showing reconstruction
loss and accuracy at each of the three stages.}
 \label{fig:sa_training}
\end{figure}

The three-stage stacked autoencoder (Table~\ref{tab:sa_architecture}) trains each stage on a progressively richer input: Stage 2 on the concatenation of Stage 1's reconstruction with the original spectrum, and Stage 3 on the concatenation of Stage 2's intermediate encoding with Stage 2's own input. Figure~\ref{fig:sa_training} displays the training history for all three stages.

The progressive increase in initial reconstruction accuracy across stages, visible in Figure~\ref{fig:sa_training}, indicates that each stage benefits from the increasingly informative input it inherits from the one before it, consistent with the stacking rationale described above.


\end{document}